\def\confName{CVPR}
\def\confYear{2027}

\def\paperTitle{\textit{Reason2Relight}: Relighting Gaussian Scenes with VLM Priors}

\def\authorBlock{
    Jonathan Schmidt \qquad
    Simon Giebenhain \qquad
    Matthias Nie{\ss}ner \\
    Technical University of Munich \\
    \ifarxiv
    {\small\href{https://\projectURL}{\texttt{\projectURL}}}
    \else
    {\tt\small \{jonathan.schmidt, simon.giebenhain, niessner\}@tum.de}
    \fi
}
\def\projectURL{jonathsch.github.io/reason2relight/}

\newif\ifreview 
\newif\ifarxiv \newcommand{\arxiv}{\arxivtrue}
\newif\ifcamera 
\newif\ifrebuttal 

\arxiv %

\ifdefined\XeTeXversion\else\pdfoutput=1\fi %
\documentclass[10pt,twocolumn,letterpaper]{article}
\ifreview \usepackage[review]{cvpr} \fi
\ifarxiv \usepackage[pagenumbers]{cvpr} \fi
\ifrebuttal \usepackage[rebuttal]{cvpr} \fi
\ifcamera \usepackage{cvpr} \fi

\usepackage{graphicx}	
\usepackage{amsmath}	
\usepackage{amssymb}	
\usepackage{booktabs}
\usepackage{times}
\usepackage{microtype}
\usepackage{epsfig}
\usepackage{caption}
\usepackage{float}
\usepackage{placeins}
\usepackage{color, colortbl}
\usepackage{stfloats}
\usepackage{enumitem}
\usepackage{tabularx}
\usepackage{xstring}
\usepackage{multirow}
\usepackage{multicol}
\usepackage{xspace}
\usepackage{url}
\usepackage{subcaption}
\usepackage{xcolor}
\usepackage[hang,flushmargin]{footmisc}
\usepackage{listings}  %
\lstdefinestyle{prompt}{basicstyle=\ttfamily\scriptsize, breaklines=true, breakatwhitespace=true, columns=fullflexible, keepspaces=true, frame=single, rulecolor=\color{gray}, framesep=3pt, xleftmargin=3pt, xrightmargin=3pt, aboveskip=2pt, belowskip=2pt}

\ifcamera \usepackage[accsupp]{axessibility} \fi

\newcommand{\nbf}[1]{{\noindent \textbf{#1.}}}

\definecolor{tablebest}{RGB}{255,190,190}
\definecolor{tablesecond}{RGB}{255,220,185}
\definecolor{tablethird}{RGB}{255,247,196}
\newcommand{\bestcell}[1]{\cellcolor{tablebest}\textbf{#1}}
\newcommand{\secondcell}[1]{\cellcolor{tablesecond}#1}
\newcommand{\thirdcell}[1]{\cellcolor{tablethird}#1}

\ifarxiv  \fi

\newcommand{\R}[1]{{%
    \textbf{%
        \ifstrequal{#1}{1}{\textcolor{red}{R#1}}{%
        \ifstrequal{#1}{2}{\textcolor{blue}{R#1}}{%
        \ifstrequal{#1}{3}{\textcolor{magenta}{R#1}}{%
        \ifstrequal{#1}{4}{\textcolor{teal}{R#1}}{%
                           \textcolor{cyan}{R#1}%
        }}}}%
    }%
}}

\makeatletter
\g@addto@macro\normalsize{%
    \setlength{\abovedisplayskip}{5pt plus 2pt}%
    \setlength{\belowdisplayskip}{5pt plus 2pt}}
\makeatother

\usepackage{xr-hyper}

\makeatletter
\newcommand*{\addFileDependency}[1]{
  \typeout{(#1)}
  \@addtofilelist{#1}
  \IfFileExists{#1}{}{\typeout{No file #1.}}
}

\makeatother

\definecolor{cvprblue}{rgb}{0.21,0.49,0.74}
\usepackage[pagebackref,breaklinks,colorlinks,allcolors=cvprblue]{hyperref}
\usepackage[capitalize]{cleveref}

\makeatletter
\long\def\rtr@firstreffield#1#2\@nil{#1}
\long\def\rtr@secondreffield#1#2#3\@nil{#2}
\def\cref@getref#1#2{%
    \expandafter\let\expandafter#2\csname r@#1@cref\endcsname%
    \expandafter\expandafter\expandafter\def%
        \expandafter\expandafter\expandafter#2%
        \expandafter\expandafter\expandafter{%
            \expandafter\rtr@firstreffield#2\@nil}}
\def\cpageref@getref#1#2{%
    \expandafter\let\expandafter#2\csname r@#1@cref\endcsname%
    \expandafter\expandafter\expandafter\def%
        \expandafter\expandafter\expandafter#2%
        \expandafter\expandafter\expandafter{%
            \expandafter\rtr@secondreffield#2\@nil}}
\makeatother

\crefname{section}{Sec.}{Secs.}
\crefname{table}{Table}{Tables}
\crefname{figure}{Fig.}{Figs.}

\ifarxiv \crefname{appendix}{App.}{Apps.}
\else \crefname{appendix}{Suppl.}{Suppls.} \fi

\begin{document}
\title{\paperTitle}
\author{\authorBlock}
\twocolumn[{%
\renewcommand\twocolumn[1][]{#1}%
\maketitle
\begingroup
    \centering
    \vspace{-8mm}
\includegraphics[width=\textwidth]{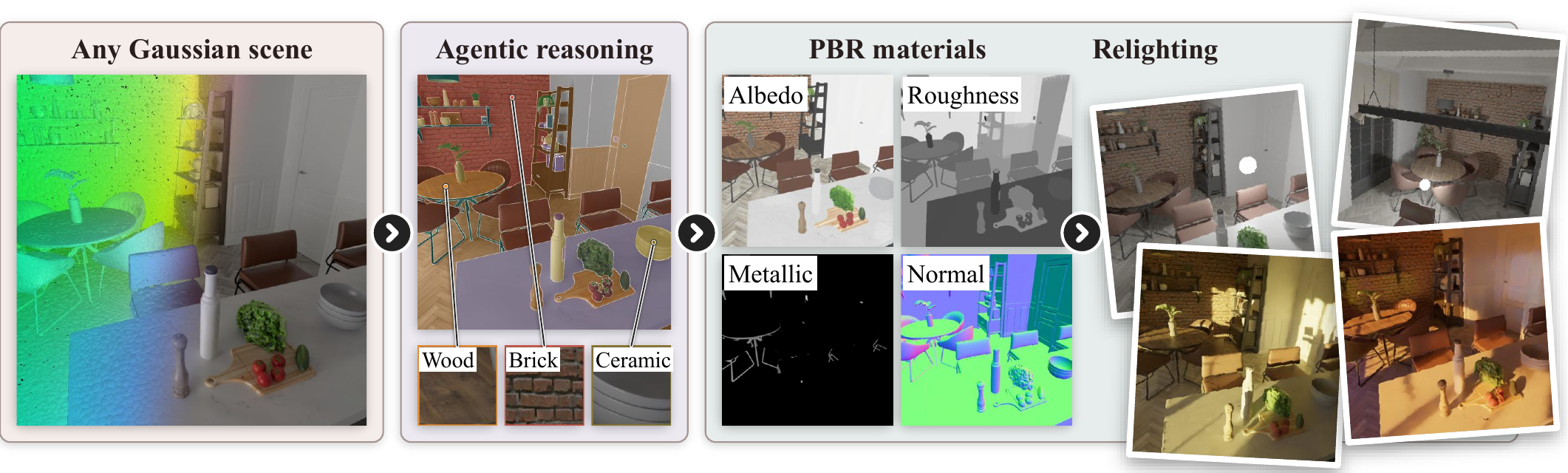}
\vspace{-5mm}
    \captionof{figure}{\textbf{Reason2Relight} takes any existing Gaussian scene as input and infers per-Gaussian PBR materials using an inverse-rendering-free, agentic framework that is robust to imperfect scene geometry and poor lighting conditions. We obtain an intrinsically decomposed version of the scene that can be relit under arbitrary illumination.} \vspace{2mm}
    \label{fig:teaser}
\endgroup
}]

\begin{abstract}
We introduce Reason2Relight, a method that converts any existing 3D Gaussian scene into a relightable representation by inferring materials through vision-language reasoning instead of inverse rendering. Recovering PBR materials from images is highly ambiguous. Inverse rendering requires accurate geometry, which real captures rarely provide, while current diffusion priors estimate roughness and metallicity inconsistently and with a systematic bias. Our key observation is that these two properties are largely semantic: they are approximately constant within an object part and follow from the surface's material and finish. We therefore segment rendered views of the scene into material parts and ask a pretrained vision-language model (VLM) to estimate their roughness and metallicity. With its world knowledge, the VLM is far more accurate than diffusion predictors. To obtain these parts, the VLM audits class-agnostic instance proposals and directs a promptable segmenter to split those that mix materials. We fuse the per-part estimates and diffusion-predicted albedo into per-Gaussian PBR attributes on the fixed geometry, without estimating the original scene illumination. 
Our method outperforms state-of-the-art inverse rendering approaches in material estimation and relighting across synthetic and real-world scenes, turning Gaussian reconstructions into high-quality relightable assets.
\end{abstract}

\section{Introduction}
\label{sec:intro}

3D Gaussians are widely used in reconstruction and generation pipelines, from multi-view optimization~\cite{kerbl2023gaussians,yu2024mipsplatting,huang2024gaussians} to feed-forward reconstruction~\cite{charatan2024pixelsplat,chen2024mvsplat,liu2026diff3r} and world models that generate explorable environments from images or text~\cite{yu2025wonderworld,schneider2025worldexplorer,hollein2026worldreconstruction,shen2026lyra}.
These methods enable high-quality novel-view synthesis, but typically bake the original illumination into the appearance, which ties each scene to the lighting it was captured or generated under.
Downstream applications such as editing or virtual object insertion under new lighting require an intrinsically decomposed scene whose physically based rendering (PBR) materials (albedo, roughness, and metallicity) respond consistently to new light sources.
Recovering these materials from ordinary image observations is challenging because the same observed appearance can be explained by different combinations of reflectance and illumination~\cite{kocsis2025iif}.

\begin{figure}[tp]
    \centering
    \setlength{\unitlength}{\dimexpr\linewidth/2156\relax}%
    \begin{picture}(2156,1138)(0,-90)
        \put(0,0){\includegraphics[width=2156\unitlength]{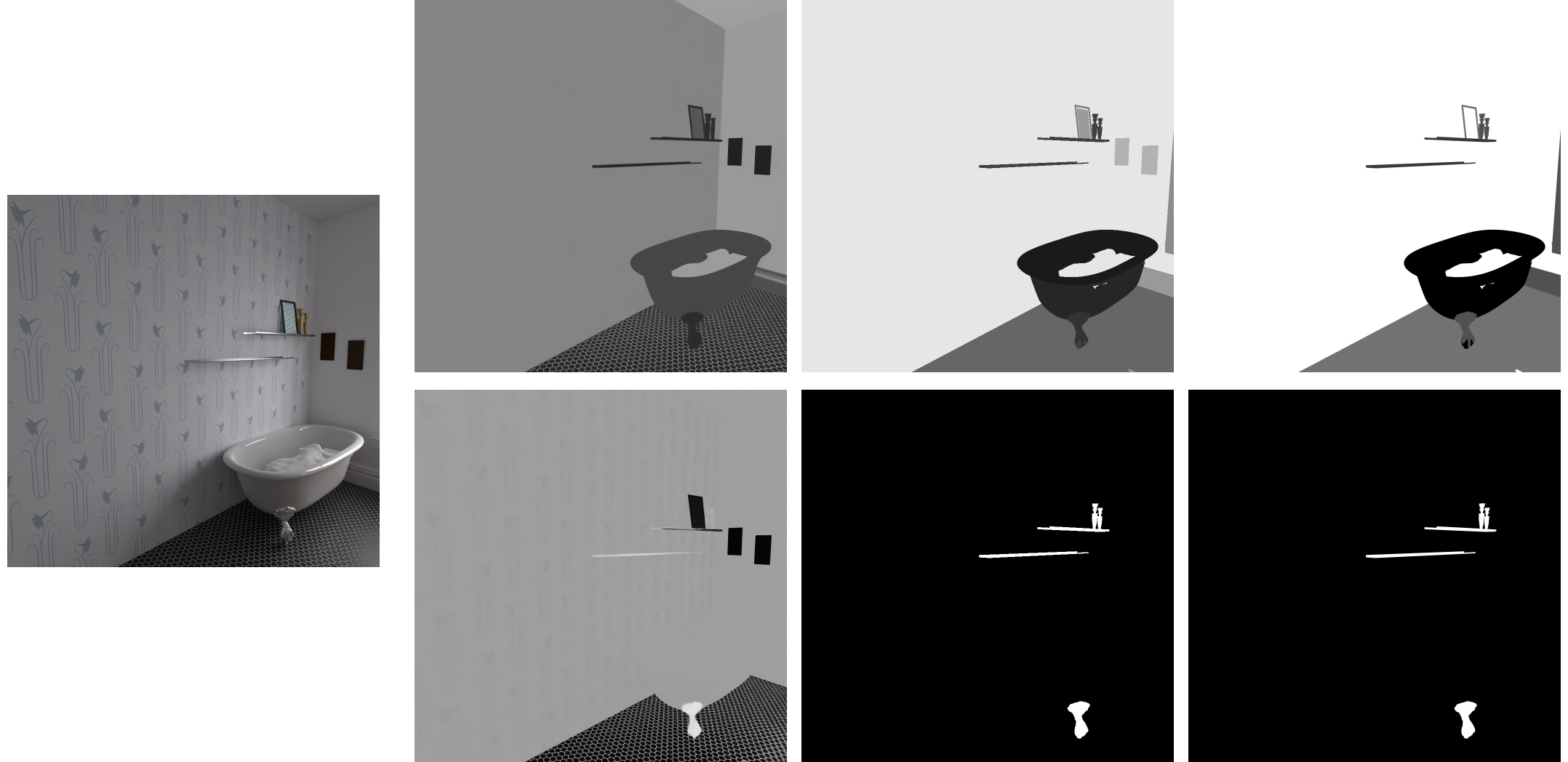}}
        \put(546,0){\rule{.4pt}{1048\unitlength}}
        \put(266,222){\makebox(0,0){\scriptsize RGB}}
        \put(826,-46){\makebox(0,0){\scriptsize RGB-X~\cite{zeng2024rgbx}}}
        \put(1358,-46){\makebox(0,0){\scriptsize Ours}}
        \put(1890,-46){\makebox(0,0){\scriptsize GT}}
    \end{picture}\par
    \vspace{-0.5em}
    \caption{\textbf{Diffusion prior failures}: RGB-X underestimates roughness (top) and assigns metallicity to nonmetallic surfaces (bottom).}
    \vspace{-7mm}
    \label{fig:diffusion_prior_failures_fipt}
\end{figure}

Existing inverse-rendering methods formulate the problem as analysis-by-synthesis, optimizing materials and illumination on reconstructed geometry to reproduce the input images~\cite{wu2023fipt,lin2025iris,kocsis2025iif,liang2024gsir,chen2025gigs,zhu2026ptirgs,yang2026eagpt}.
At scene scale, this requires accounting for spatially varying illumination and indirect light transport.
FIPT~\cite{wu2023fipt} and Intrinsic Image Fusion (IIF)~\cite{kocsis2025iif} achieve impressive results under the assumption of near perfect meshes, but geometric inaccuracies can distort their recovered materials.
This limits their applicability to real scenes, where even geometry reconstructed from dense, high-resolution captures such as ScanNet++~\cite{yeshwanthliu2023scannetpp} remains imperfect.
Gaussian-based methods, such as GS-IR~\cite{liang2024gsir}, GI-GS~\cite{chen2025gigs}, and PTIR-GS~\cite{zhu2026ptirgs}, model lighting with a single distant environment map, which does not hold for indoor scenes lit by local emitters, while EAG-PT~\cite{yang2026eagpt} assumes purely diffuse surfaces.
To better constrain the optimization, recent work~\cite{kocsis2025iif,du2025gsid,langsteiner2025matspray} incorporates material priors from diffusion-based predictors~\cite{kocsis2024iid,zeng2024rgbx,sun2025ouroboros}.
However, these predictors learn from synthetic datasets in which reliable roughness and metallicity labels are rare~\cite{roberts2021hypersim,zhu2022learning}.
As we show in \cref{fig:diffusion_prior_failures_fipt}, their estimates are inaccurate and biased.
We therefore seek to estimate materials without relying on accurate light transport or on predictors trained on scarce material labels.

To this end, we introduce \textit{Reason2Relight}, which equips an existing Gaussian scene with PBR materials by identifying what each object part is made of, rather than fitting the materials through inverse rendering.
While large diffusion models drive much of the recent progress in inverse and forward rendering~\cite{liang2025diffusionrenderer,he2025unirelight}, we find that the world knowledge of a pretrained vision-language model (VLM) gives considerably more accurate roughness and metallicity estimates.
Roughness and metallicity are largely determined by what a surface is made of and how it is finished, and they tend to be uniform across an object part.
A VLM can therefore judge them once per part without material-specific training, which sidesteps the lack of reliable roughness and metallicity supervision.
For this, each part must contain only one material.
Off-the-shelf instance segmentation models do not ensure this, because they often merge different materials, such as a chair seat and its frame, into a single mask.
We therefore render views of the input scene, and a VLM reviews each mask and proposes text queries for a promptable segmenter, which splits mixed regions into parts of a single material.
Next, a VLM estimates roughness and metallicity for all regions of a view in a single query, while a diffusion model supplies spatially varying albedo.
Finally, we fuse these per-view estimates into per-Gaussian attributes on the fixed geometry and apply learned per-part affine leveling that absorbs inconsistencies between views.
Because the fusion never shades the scene, it avoids both the noisy gradients of differentiable light transport~\cite{azinovic2019inverse} and estimating the original illumination, which is ambiguous when materials are unknown~\cite{ramamoorthi2001signal,wu2023fipt}.
The resulting scenes can be relit directly with existing Gaussian PBR renderers, from path tracing to real-time shading.
On both synthetic and real-world scenes, our method outperforms mesh- and Gaussian-based inverse-rendering baselines, and enables photorealistic relighting.

\noindent Overall, our contributions are:
\begin{itemize}
    \item A training-free estimation scheme for dense roughness and metallicity maps that queries a pretrained VLM instead of learning from scarce material supervision.
    \item A material-part segmentation stage in which a VLM audits masks and directs a promptable segmenter to split them into parts of uniform roughness and metallicity.
\end{itemize}

\section{Related work}
\label{sec:related}

\nbf{2D intrinsic decomposition}
Intrinsic image decomposition is a highly underconstrained problem due to ambiguity between reflectance and illumination~\cite{kocsis2025iif}.
Early approaches separate reflectance from shading~\cite{bell2014iiw}; later learning-based methods jointly predict materials, geometry, and lighting~\cite{li2020inverse}.
More recently, pretrained diffusion models have enabled detailed prediction of albedo, roughness, and metallicity from individual images~\cite{kocsis2024iid,zeng2024rgbx,luo2024intrinsicdiffusion,ke2025marigold,sun2025ouroboros}.
To address inconsistent predictions across observations, video and multi-view methods exploit temporal and cross-view information~\cite{liang2025diffusionrenderer,he2025unirelight,li2025idarb,wu2025mvinverse}, while Geo-ID~\cite{dirik2026geoid} uses geometric consensus to couple pretrained single-view estimators at inference time.
ReasonX~\cite{dirik2026reasonx} incorporates semantic reasoning through multimodal-model comparisons that supervise fine-tuning of intrinsic predictors.
Multimodal models also assign materials to individual 3D assets, either by retrieving library materials per part~\cite{fang2024makeitreal} or by suggesting roughness and metalness for manual adjustment~\cite{wang2024boosting}, and estimate mechanical properties for simulation~\cite{xu2025gaussianproperty}.
Our approach instead directly queries a VLM for per-instance roughness and metallicity, retaining diffusion-derived albedo without fine-tuning an intrinsic predictor.

\nbf{Scene-level inverse rendering}
Scene-level inverse rendering estimates materials and illumination by explaining multi-view observations through a rendering model~\cite{yao2022neilf,wu2023fipt}.
Neural lighting representations and radiometric constraints account for spatially varying illumination and inter-reflections~\cite{zhang2023neilfpp,hadadan2023invnerad}, while explicit emitter estimation enables light editing in indoor scenes~\cite{wu2023fipt} and for emissive objects~\cite{jeong2024esrnerf}.
More recently, IRIS~\cite{lin2025iris} extends reconstruction to LDR images by jointly estimating materials, HDR illumination, and camera response.
IIF~\cite{kocsis2025iif} further incorporates diffusion priors, fusing inconsistent single-view predictions into a probabilistic material field and then refining a compact set of per-object material parameters through inverse path tracing.
These methods remain coupled to the geometric accuracy and light-transport assumptions of the renderer.
Our approach instead estimates materials from image and semantic priors and fuses them onto fixed Gaussian geometry, without inverse path-tracing optimization.

\nbf{Relightable Gaussians}
Soon after 3DGS~\cite{kerbl2023gaussians} appeared, extensions added shading models and material--lighting decomposition to enable relighting~\cite{liang2024gsir,jiang2024gaussianshader,gao2024relightable}.
Subsequent approaches advance Gaussian inverse rendering through deferred shading~\cite{chen2025gigs,gu2025irgs,sabae2026aegir}, differentiable Gaussian ray tracing~\cite{gu2025irgs,han2026radiogs,zhu2026ptirgs}, and radiance consistency constraints~\cite{sun2025svgir,han2026radiogs}.
Recent work further incorporates path-traced light transport~\cite{zhu2026ptirgs,yang2026eagpt} and explicit emitters~\cite{yang2026eagpt,sabae2026aegir}.
Diffusion-guided approaches incorporate learned material priors into Gaussian inverse rendering~\cite{du2025gsid,langsteiner2025matspray}, with MatSpray transferring per-view PBR predictions onto Gaussian geometry and learning a merger to improve cross-view consistency.
Because these methods optimize materials jointly with the scene illumination, errors in the lighting model propagate into the recovered materials.
Our approach differs from all of these methods: it recognizes roughness and metallicity through VLM reasoning over material parts instead of fitting them by optimization or predicting them with a diffusion model, and fuses them with diffusion-derived albedo onto fixed Gaussian geometry without estimating the illumination.

\section{Method}
\label{sec:method}

\begin{figure*}[tp]
    \centering
    \includegraphics[width=\linewidth]{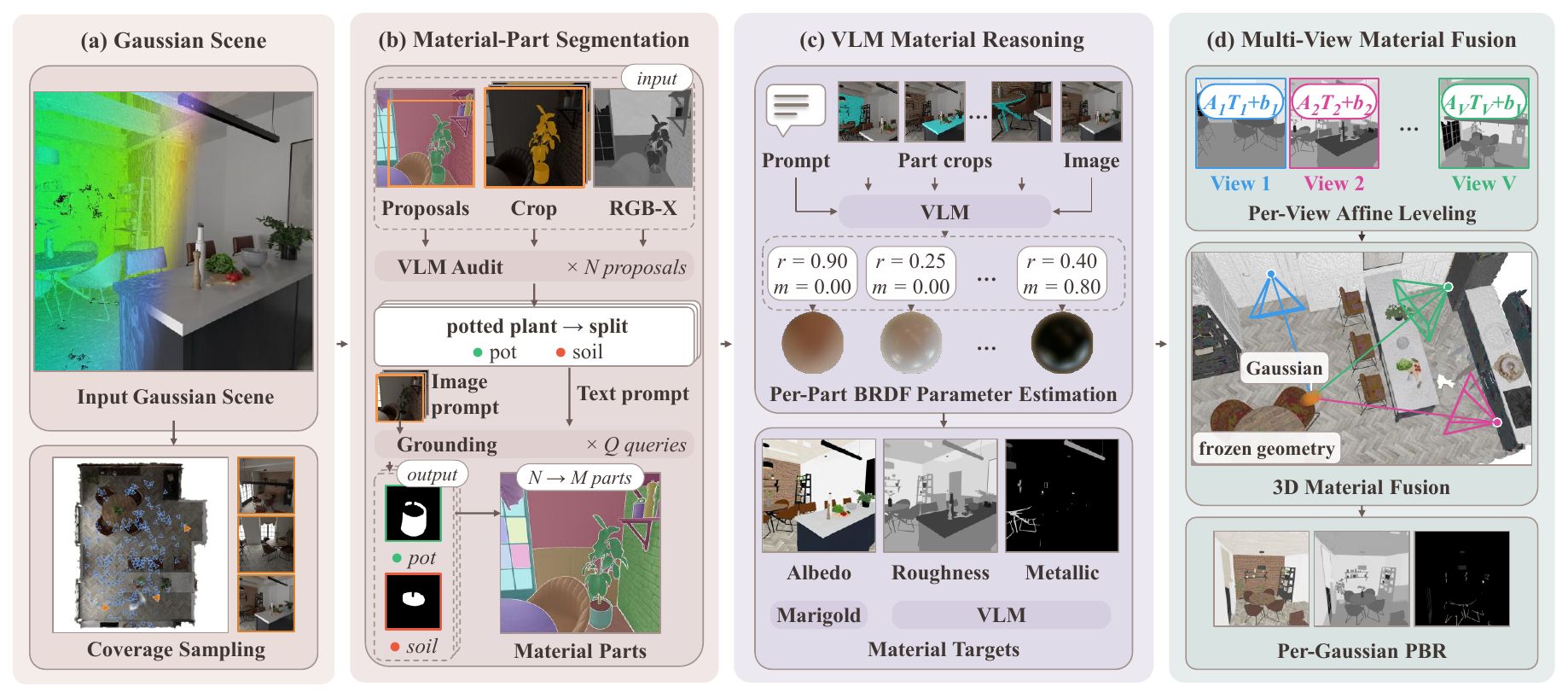}
\vspace{-7mm}    \caption{\textbf{Method overview.} (a) Starting from an existing Gaussian scene, we sample views with a maximum-coverage strategy (\cref{subsec:view-sampling}). (b) Material-part segmentation splits each rendered view into regions (\cref{subsec:instance-seg}), and (c) a VLM infers PBR parameters for every region (\cref{subsec:vlm-mat}). (d) Per-region affine leveling fuses the view-inconsistent predictions into a consistent 3D material field (\cref{subsec:fusion}), which we relight with Gaussian path tracing (\cref{subsec:render}).}
    \label{fig:method}
\vspace{-5mm}
\end{figure*}

Given an existing Gaussian scene $\mathcal{G}$, we recover per-Gaussian materials for physically based relighting.
As shown in \cref{fig:method}, we render views of the scene, prepare its geometry, split each view into material parts, and infer their materials.
We then fuse the per-view estimates on the prepared geometry and relight the result with Gaussian path tracing.

\subsection{Preliminaries}
\label{subsec:preliminary}

We represent the prepared scene with planar Gaussian surfels~\cite{huang2024gaussians}, $\mathcal G=\{\mathcal G_k\}_{k=1}^{K}$.
Each surfel $\mathcal G_k=(\boldsymbol\mu_k,\mathbf q_k,\mathbf s_k,\sigma_k,\mathbf c_k)$ stores a center, an orientation that defines its surface normal, two in-plane scales, an opacity, and spherical harmonic coefficients~\cite{kerbl2023gaussians}.
For relighting, we replace the baked appearance $\mathbf c_k$ with material attributes $\mathbf p_k=[\mathbf a_k^\top,r_k,m_k]^\top$: albedo, roughness, and metallicity.

\subsection{Gaussian scene preparation}
\label{subsec:view-sampling}

\nbf{View sampling}
We select views with greedy coverage-based camera selection~\cite{fleishman1999automatic,song2015robot} on an occupancy grid built from the Gaussian centers and opacities.
Candidate cameras keep clearance from the geometry, and we reject views dominated by nearby geometry or empty space.
Each step adds the view whose rays hit the most voxels from azimuth bins not yet covered for those voxels.
An upward-looking pass improves ceiling coverage.

\nbf{Conversion and normal fitting}
For a volumetric Gaussian input, we initialize one surfel per Gaussian with the same center, opacity, and appearance.
Its first two local axes and scales define the surfel plane, and its third axis defines the initial normal.
With the number of surfels fixed, we refine the scene against RGB renders of the input Gaussians.
The loss combines the photometric L1 and SSIM terms of~\cite{kerbl2023gaussians}, a cosine distance to per-view MoGe-2 normals~\cite{wang2025moge2}, the depth-normal and depth-distortion regularizers of~\cite{huang2024gaussians}, and a smoothness term that penalizes the cosine difference between the normals of nearby surfels with similar orientations, ignoring the normal sign.
We weight the L1, SSIM, normal, and depth-normal terms by 0.4, 0.1, 1.6, and 0.5.
Inputs that already consist of planar Gaussians skip the conversion.

\subsection{Material-part segmentation}
\label{subsec:instance-seg}

We estimate one roughness and metallicity pair per region and let albedo vary spatially.
This makes per-region VLM queries possible, but only if each region contains a single material.
Initial masks $\{M_j\}_{j=1}^{J}$ from CropFormer~\cite{qi2023cropformer} often group several materials within one object, so we split them at material boundaries.
We omit the view index in this section.

\nbf{Mask audit}
For each RGB view $I$, we create an overlay $O^{\mathrm{seg}}$ that draws all mask boundaries on $I$ and labels each mask with its ID.
Since parts of one object can differ mainly in finish, we also provide a roughness map $H$, the pixelwise median of 16 diffusion predictions~\cite{zeng2024rgbx}, whose spatial changes help the VLM separate such parts.
For mask $M_j$, we extract an RGB crop $B_j$ and an annotated copy $\widetilde B_j$ showing its boundary.
The segmentation VLM $\mathcal V_{\mathrm{seg}}$ audits all masks in one call per view as
\begin{equation}
    \bigl(d_j,\mathcal Q_j\bigr)_{j=1}^{J}
    = \mathcal V_{\mathrm{seg}}\bigl(I,O^{\mathrm{seg}},H,(B_j,\widetilde B_j)_{j=1}^{J}\bigr),
    \label{eq:mask-audit}
\end{equation}
where $d_j$ is the decision to keep, split, or mark the region as uncertain, and $\mathcal Q_j$ contains text queries for all parts except the dominant one, which remains as the residual.

\nbf{Part grounding}
For each query $q \in \mathcal Q_j$ of a region marked for splitting, a promptable segmenter $\mathcal S$~\cite{liang2026wevisone} predicts soft part masks $\mathcal S(B_j,q)$ on the parent crop $B_j$.
$\mathcal V_{\mathrm{seg}}$ writes each query in $\mathcal Q_j$ as one sentence that describes the part's appearance, its owning object, and its location.
Small parts are often missed at the native crop size, so we upsample every crop to at least $512^2$ pixels before grounding.
If $\mathcal S$ rejects a query because the part is absent, we drop that part.
We threshold the soft masks at 0.5, map them back to image coordinates, and clip them to $M_j$, keeping proposals with at least 30\% of their area inside the parent.
The smallest clipped mask owns overlapping pixels, and the residual keeps the parent label.
If the proposals cover the entire parent, we keep its original mask.

\nbf{Unlabeled regions}
CropFormer leaves some pixels without a mask.
We treat them as one additional parent that $\mathcal V_{\mathrm{seg}}$ audits and $\mathcal S$ splits within connected pieces of at least 256 pixels.
Pixels that no part claims form one region per connected piece, and smaller pieces stay unlabeled.
The resulting masks are defined independently in each view.

\begin{figure*}[t]
    \centering
    \includegraphics[width=\linewidth]{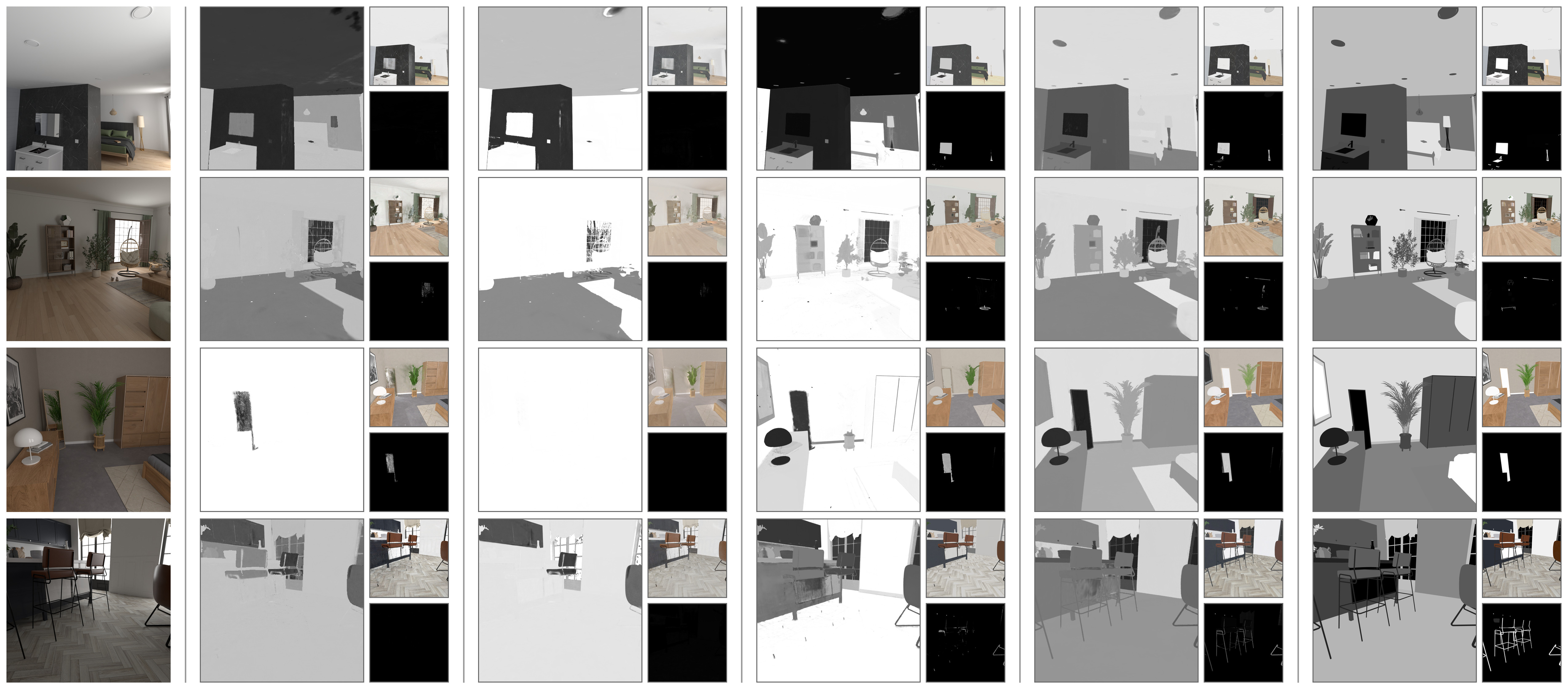}\par
    \vspace{1pt}
    {\footnotesize
    \newcommand{\materialheading}[2]{\rlap{\hspace{#1\linewidth}\makebox[0pt]{#2}}}
    \makebox[\linewidth]{%
        \materialheading{0.05652}{RGB}%
        \materialheading{0.20690}{FIPT~\cite{wu2023fipt}}%
        \materialheading{0.38429}{IRIS~\cite{lin2025iris}}%
        \materialheading{0.56169}{IIF~\cite{kocsis2025iif}}%
        \materialheading{0.73908}{Ours}%
        \materialheading{0.91647}{GT}%
        \hfill
    }\par}
\vspace{-2mm}
\caption{\textbf{Qualitative comparison on synthetic scenes}: While mesh-based methods struggle with thin structures and small objects, our method recovers clean materials for all objects, even in scenes with diffuse lighting where specularity can hardly be inferred from RGB observations. Each panel depicts roughness (left), albedo (upper right), and metallicity (lower right). Brighter grayscale values indicate higher roughness/metallicity values. Albedo is scale-aligned to GT.}
    \label{fig:materials_qualitative}
    \vspace{-5mm}
\end{figure*}

\subsection{VLM material inference}
\label{subsec:vlm-mat}

Given the RGB render $I_i$ of view $i$ and its $J_i$ material masks $R_{ij}$ from \cref{subsec:instance-seg}, we estimate a roughness and metallicity pair $(r_{ij},m_{ij})$ for each region.

\nbf{Region-level inference}
Following~\cite{yang2023som}, an overlay $O_i$ outlines all regions, and a list $\mathcal D_i$ records their IDs, area fractions, bounding boxes, and centroids.
Each region covering at least $0.05\%$ of the image is numbered on $O_i$ and receives a crop pair in $\mathcal C_i$: a padded crop of its bounding box and a copy outlining its mask, placed side by side and enlarged to at least 256 pixels in height.
The VLM $\mathcal V_{\mathrm{mat}}$ maps these inputs to one prediction per region,
\begin{equation}
    \bigl(r_{ij},m_{ij},e_{ij}\bigr)_{j=1}^{J_i}
    = \mathcal V_{\mathrm{mat}}\bigl(I_i,O_i,\mathcal D_i,\mathcal C_i\bigr),
    \label{eq:vlm-region-inference}
\end{equation}
where $r_{ij},m_{ij}\in[0,1]$ denote roughness and metallicity, and $e_{ij}$ contains object and material descriptions, as well as confidence.
The prompt anchors the roughness scale, treats an ideal mirror as $(r_{ij},m_{ij})=(0,1)$, and asks for cues such as reflection sharpness, highlight tint, and surface sheen.
Smaller regions receive no number or crop, and the VLM estimates them only from the full view and their entry in $\mathcal D_i$.

\nbf{Dense material maps}
Marigold~\cite{pavlovic2026marigoldv2} supplies dense albedo $\mathbf a_i$, which retains color and texture variation within a region.
Its predictions are very dark on mirrors and suppress their reflections, so when $e_{ij}$ identifies a mirror, we set its albedo to white and $(r_{ij},m_{ij})$ to $(0,1)$.
We copy each pair $(r_{ij},m_{ij})$ to every pixel of $R_{ij}$ to obtain dense maps $r_i$ and $m_i$, assigning roughness $1$ and metallicity $0$ to pixels without an estimate.
Stacking them with albedo gives the five-channel target $\mathbf T_i(\mathbf u)=[\mathbf a_i(\mathbf u)^\top,r_i(\mathbf u),m_i(\mathbf u)]^\top$ at pixel $\mathbf u$.

\subsection{3D material fusion}
\label{subsec:fusion}

Given the targets $\mathbf T_i$ and the prepared scene $\mathcal G$, we recover a material vector $\mathbf p_k$ for each Gaussian.
Independent views can assign different values to the same surface, and fusion reconciles them by fitting one set of attributes shared across views.

\nbf{Material rendering}
We render a material map $\mathbf P_i$ for each view by alpha-compositing the attributes $\mathbf p_k$ as in Gaussian splatting~\cite{kerbl2023gaussians}, normalized by the accumulated opacity.
Shared Gaussian attributes couple the views even when region labels are assigned independently.

\nbf{Per-region affine leveling}
Following Intrinsic Image Fusion~\cite{kocsis2025iif}, we level the target of each region in each view with a learned affine map,
\begin{equation}
    \widetilde{\mathbf T}_i(\mathbf u)
    = \operatorname{clip}_{[0,1]}\bigl(\mathbf A_{ij}\mathbf T_i(\mathbf u)+\mathbf b_{ij}\bigr),
    \quad j=j_i(\mathbf u),
    \label{eq:fusion-affine-alignment}
\end{equation}
where $j_i(\mathbf u)$ is the region label of $\mathbf u$, with a background label for unlabeled pixels.
$\mathbf A_{ij}=\operatorname{diag}(\mathbf A^a_{ij},s^r_{ij},s^m_{ij})$ combines a $3\times3$ albedo color matrix with scalar roughness and metallicity scales, and $\mathbf b_{ij}\in\mathbb R^5$ holds the offsets.

\nbf{Optimization}
On fixed geometry, we optimize the material attributes and leveling maps with
\begin{equation}
    \begin{aligned}
        \mathcal L &= \operatorname{mean}_{i,\mathbf u}\lVert\mathbf P_i(\mathbf u)-\widetilde{\mathbf T}_i(\mathbf u)\rVert_1 + \lambda_{\mathrm{reg}} E^{\mathrm{id}},\\
        E^{\mathrm{id}} &= \operatorname{mean}_i \textstyle\sum_j \omega_{ij}\bigl(\lVert\mathbf A_{ij}-\mathbf I\rVert_F^2+\lVert\mathbf b_{ij}\rVert^2\\
        &\qquad+\lVert\mathbf A^a_{ij}\mathbf A^{a\top}_{ij}-\mathbf I\rVert_F^2\bigr),
    \end{aligned}
    \label{eq:material-fusion}
\end{equation}
where albedo is compared in linear RGB, $\omega_{ij}$ is the pixel fraction of region $j$ in view $i$, and $\lambda_{\mathrm{reg}}=0.1$.

\subsection{Rendering}
\label{subsec:render}

For each target view, we rasterize the Gaussian scene to obtain depth, shading normals, and material parameters.
We shade the resulting surface points with a metallic--roughness BRDF that combines Lambertian diffuse reflection with GGX microfacet specular reflection~\cite{burley2012disney}.
Under local lights or environment maps, PTIR-GS~\cite{zhu2026ptirgs} traces shadow rays for direct-light visibility and multi-bounce paths for indirect illumination.
We denoise the resulting images with OIDN~\cite{afra2026oidn}, using rasterized albedo and shading normals as guides.

\subsection{Implementation details}
\label{subsec:impl-details}

We implement our pipeline in PyTorch~\cite{paszke2019pytorch} and adopt the custom CUDA/OptiX logic from PTIR-GS~\cite{zhu2026ptirgs} for path tracing. As our segmentation VLM $\mathcal{V}_{\mathrm{seg}}$ we use GPT-6.1 Terra~\cite{openai2026gpt61terra} via the Codex CLI~\cite{openai2026codexcli}. For $\mathcal S$ we use WeVisOne-VL-4B~\cite{liang2026wevisone} in its segmentation mode, with the upstream segmentation prompt template, one referring expression per call, greedy decoding, and the default maximum input size; parent crops include a 15\% margin on each side. For the material VLM $\mathcal{V}_{\mathrm{mat}}$ we use Claude Opus 5.5~\cite{anthropic2026opus} via the Claude Code CLI~\cite{anthropic2026claudecode}. The supplementary lists both prompts and compares the cost and quality of different VLMs. Once the priors are obtained from the VLMs, running our pipeline end-to-end takes around 3 hours. 
All experiments were conducted on a single NVIDIA RTX A6000 GPU.

\section{Experiments}
\label{sec:experiments}

\begin{figure*}[t]
    \centering
    \includegraphics[width=\linewidth]{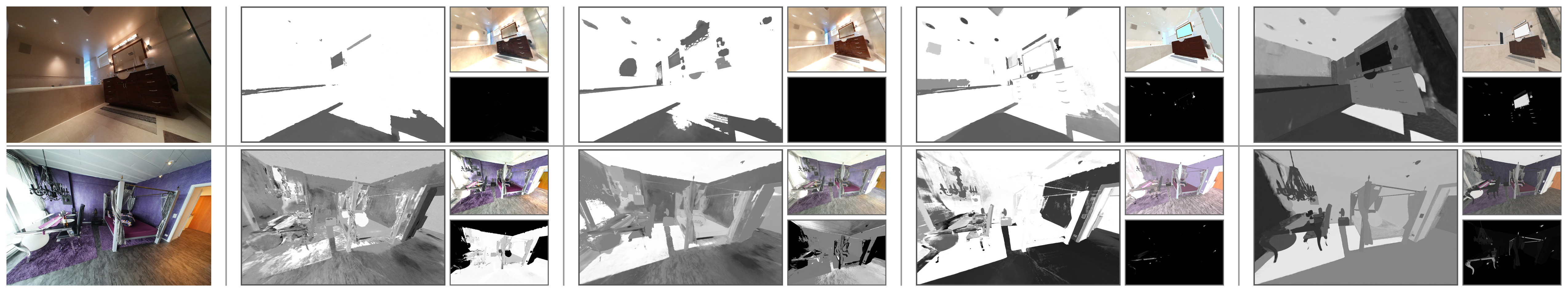}\par
    \vspace{1pt}
    {\footnotesize
    \newcommand{\materialheading}[2]{\rlap{\hspace{#1\linewidth}\makebox[0pt]{#2}}}
    \makebox[\linewidth]{%
        \materialheading{0.069443}{RGB}%
        \materialheading{0.251750}{FIPT~\cite{wu2023fipt}}%
        \materialheading{0.467029}{IRIS~\cite{lin2025iris}}%
        \materialheading{0.682307}{IIF~\cite{kocsis2025iif}}%
        \materialheading{0.897586}{Ours}%
        \hfill
    }\par}
        \vspace{-2mm}
\caption{\textbf{Material estimation on ScanNet++}~\cite{yeshwanthliu2023scannetpp} scenes e7af285f7d (top) and 4517d988d8 (bottom). Our method reliably identifies metallic items in both scenes, and produces clean and plausible roughness maps, where baselines predict overly diffuse materials and bake illumination into the albedo. Panels show roughness (left), albedo (upper right), and metallicity (lower right).}
    \label{fig:materials_scannetpp}
    \vspace{-2mm}

\end{figure*}

\begin{figure*}[t]
    \centering
    \includegraphics[width=\linewidth]{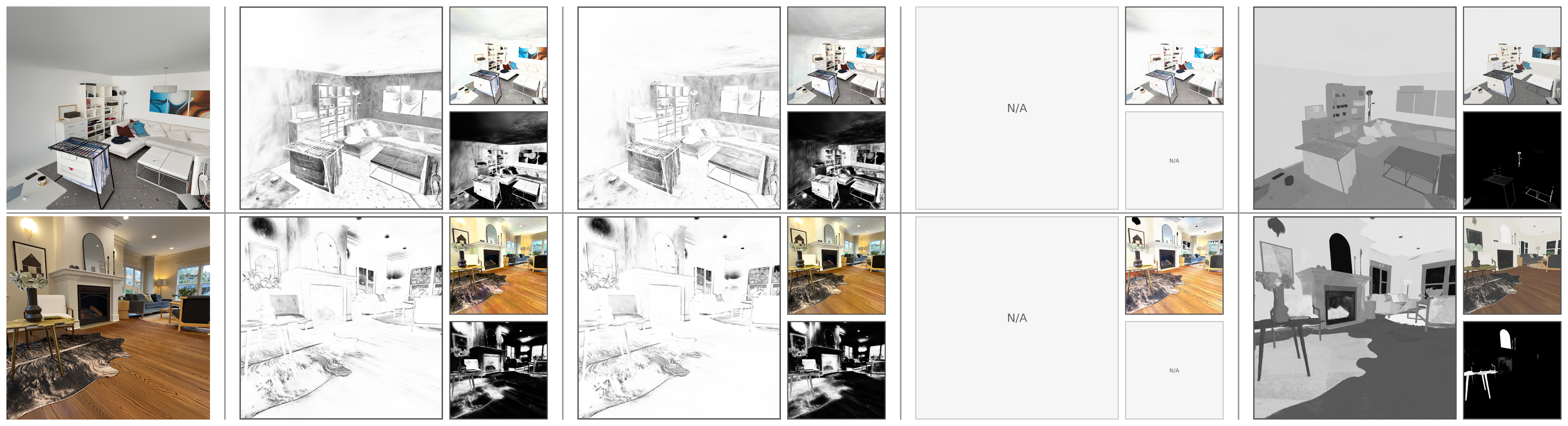}\par
    \vspace{1pt}
    {\footnotesize
    \newcommand{\materialheading}[2]{\rlap{\hspace{#1\linewidth}\makebox[0pt]{#2}}}
    \makebox[\linewidth]{%
        \materialheading{0.069056}{RGB}%
        \materialheading{0.251078}{GS-IR~\cite{liang2024gsir}}%
        \materialheading{0.466550}{GI-GS~\cite{chen2025gigs}}%
        \materialheading{0.682022}{EAG-PT~\cite{yang2026eagpt}}%
        \materialheading{0.897494}{Ours}%
        \hfill
    }\par}
        \vspace{-2mm}
    \caption{\textbf{Material estimation on Echo-3 scenes~\cite{spaitial2026echo3gallery}}: Previous Gaussian-based inverse rendering methods struggle to recover PBR materials at scene scale, or only model diffuse materials, while our method recovers high-quality materials.}
    \label{fig:materials_echo3}
            \vspace{-4mm}

\end{figure*}

\begin{table}[t]
\centering
\caption{\textbf{Material estimation on synthetic scenes}: Compared to existing inverse rendering approaches, our reasoning-based method robustly handles noisy geometry and thus recovers PBR materials with lower error across a diverse set of synthetic scenes from \cite{resources16} and Physicl~\cite{physicl2026}. Albedo maps are scale-aligned before scoring. {\setlength{\fboxsep}{1pt}\colorbox{tablebest}{\textbf{Best}}, \colorbox{tablesecond}{second}, and \colorbox{tablethird}{third}} results are highlighted.}
\label{tab:mat_synthetic}
        \vspace{-2mm}

\resizebox{\columnwidth}{!}{%
\begin{tabular}{l*{7}{c}}
    \toprule
    & \multicolumn{3}{c}{Albedo} & Rough. & \multicolumn{3}{c}{Metal.} \\
    \cmidrule(lr){2-4}\cmidrule(lr){5-5}\cmidrule(lr){6-8}
    Method                      & PSNR $\uparrow$   & SSIM $\uparrow$  & LPIPS $\downarrow$ & RMSE $\downarrow$ & RMSE $\downarrow$ & IoU $\uparrow$   & F1 $\uparrow$ \\
    \midrule
    FIPT~\cite{wu2023fipt}       & \secondcell{21.83} & \thirdcell{0.798} & 0.279             & \secondcell{0.232} & 0.093             & \thirdcell{0.185}  & 0.070 \\
    IRIS~\cite{lin2025iris}      & 20.22             & 0.790             & \thirdcell{0.251}  & \thirdcell{0.233}  & \thirdcell{0.080}  & 0.150             & 0.043 \\
    IIF~\cite{kocsis2025iif}     & 19.65             & \secondcell{0.834} & \secondcell{0.223} & 0.316             & \secondcell{0.046} & \secondcell{0.438} & \secondcell{0.340} \\
    \midrule
    GS-IR~\cite{liang2024gsir}   & 14.66             & 0.692             & 0.438             & 0.337             & 0.262             & 0.035             & 0.143 \\
    GI-GS~\cite{chen2025gigs}    & 14.46             & 0.707             & 0.399             & 0.346             & 0.241             & 0.047             & \thirdcell{0.174} \\
    EAG-PT~\cite{yang2026eagpt}  & \thirdcell{20.49}  & 0.784             & 0.286             & --                & --                & --                & -- \\
    \midrule
    Ours                        & \bestcell{23.70}   & \bestcell{0.882}   & \bestcell{0.153}   & \bestcell{0.157}   & \bestcell{0.039}   & \bestcell{0.635}   & \bestcell{0.513} \\
    \bottomrule
\end{tabular}%
}
\vspace{-5mm}

\end{table}

\subsection{Evaluation protocol}

\nbf{Datasets}
For quantitative evaluation, we use nine synthetic indoor scenes: four from~\cite{resources16} and five from Physicl~\cite{physicl2026}, a curated dataset of 6.5K artist-created scenes with full PBR materials and explicit light emitters.
We convert all scenes to Blender and simplify all materials to opaque surfaces with albedo, roughness, and metallicity.
For each scene, we render 200 training views and 20 held-out views, together with reference material maps and moving-bulb sequences.
We fit planar Gaussians following~\cite{huang2024gaussians}, use MCMC densification~\cite{kheradmand20243d} with a budget of 5 million primitives, and directly regularize the rendered normals with MoGe-2 estimates~\cite{wang2025moge2}.

For qualitative evaluation, we use ScanNet++~\cite{yeshwanthliu2023scannetpp} scenes and existing Gaussian scenes from SpAItial's Echo-3 gallery~\cite{spaitial2026echo3gallery}.
On ScanNet++, we fit Gaussians with the same optimization as on the synthetic scenes using the posed DSLR images.
For the Echo-3 scenes, we sample and render views from the supplied Gaussians and convert them to planar Gaussians as described in \cref{subsec:view-sampling}. In all experiments, we use 200 views for inferring and fusing materials and normals.

\nbf{Baselines}
We run FIPT~\cite{wu2023fipt}, IRIS~\cite{lin2025iris}, and IIF~\cite{kocsis2025iif} on MonoSDF~\cite{yu2022monosdf} meshes reconstructed with MoGe-2 depth and normal cues.
FIPT uses standard-dynamic-range inputs and IRIS's emitter estimates.
IRIS uses our Marigold albedo, and IIF uses our material priors and per-view masks for prior fusion.
IRIS and IIF use 3D-consistent GT instance labels where they need them.
GS-IR~\cite{liang2024gsir} and GI-GS~\cite{chen2025gigs} fit normals and materials on fixed geometry, starting from a shared Gaussian reconstruction on synthetic scenes and the supplied Gaussians on Echo-3 scenes.
EAG-PT~\cite{yang2026eagpt} is initialized from the same Gaussian scenes as ours, and uses MoGe-2 normals and estimated emitter masks.

\subsection{Material estimation}
\label{subsec:res-mat-estimation}

\begin{figure*}[t]
    \centering
    \includegraphics[width=\linewidth]{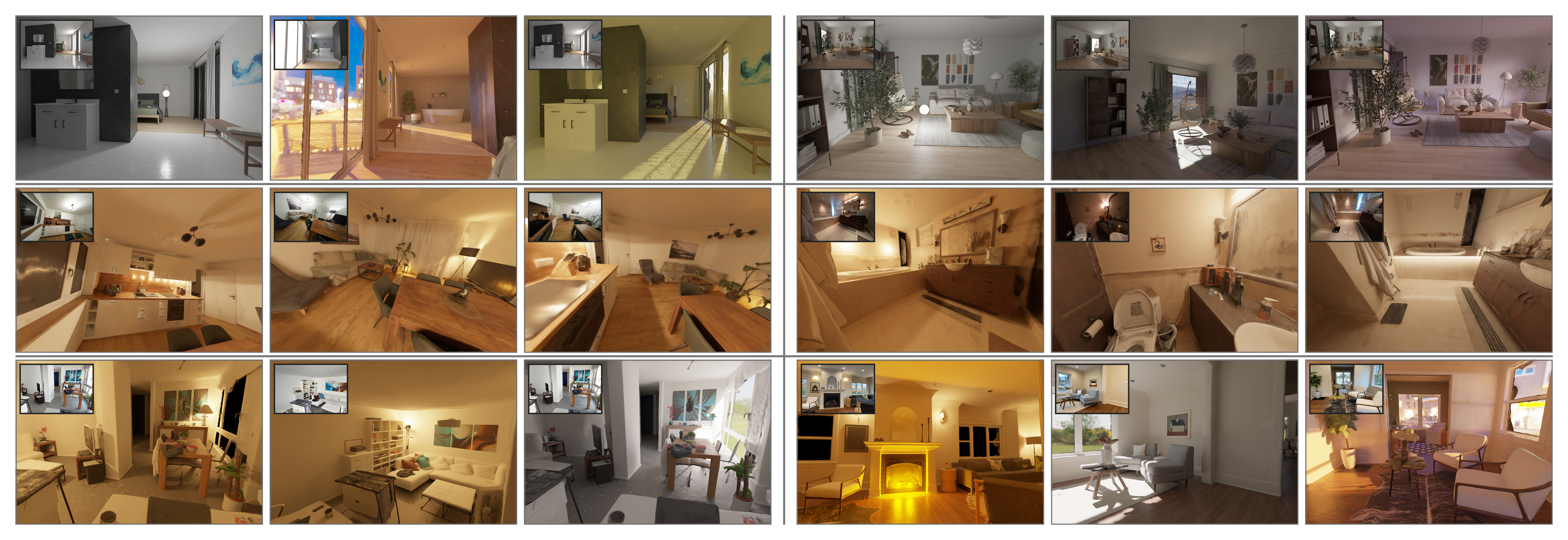}
            \vspace{-5mm}
\caption{\textbf{Relightings}: We show renderings from our method using different illumination settings. Scenes are taken from the synthetic Physicl dataset~\cite{physicl2026} (top), ScanNet++~\cite{yeshwanthliu2023scannetpp} (middle), and Echo-3~\cite{spaitial2026echo3gallery} (bottom). For a comparison to baselines, please refer to the supplementary.}
    \label{fig:relighting_qualitative}
            \vspace{-2mm}

\end{figure*}

\cref{tab:mat_synthetic} compares material estimates on the held-out views of all nine synthetic scenes.
We exclude emitter pixels, and align albedo per view and color channel with the GT before scoring. Roughness and metallicity are scored directly without alignment.
Metallic pixels are sparse, so predicting zero metallicity everywhere can still yield a low RMSE.
We therefore also report pooled pixel IoU at a metallicity threshold of 0.5 and part-level F1 over all annotated parts in all views.
A part is metallic if most of its reference pixels exceed 0.5 and predicted metallic if its mean prediction does.
Each part therefore counts equally, regardless of its size.
Our method leads across all reported metrics.
IIF receives the same material priors as our method, yet its final estimates are less accurate than its own fused priors before inverse path tracing.
On imperfect geometry, inverse rendering can therefore degrade good priors instead of refining them.
In \cref{fig:materials_qualitative} we qualitatively compare our approach to baselines. 
Our method consistently obtains the most accurate roughness values even for tiny objects, and recovers the thin metal frames of the kitchen stools that all baselines largely miss.
For readability, we show only the three mesh-based baselines. The supplementary compares all methods qualitatively.

On ScanNet++ (\cref{fig:materials_scannetpp}), our method separates the bathroom mirror from the surrounding tiles as a smooth, metallic surface.
The albedo maps also show less of the light spill around the vanity visible in the baselines.
In the bedroom, our method limits metallicity to the metal bed frame and furniture legs, whereas FIPT and IRIS mark most of the room as metallic.

In \cref{fig:materials_echo3} we compare our method to Gaussian-based inverse rendering methods on the Echo-3 scenes~\cite{spaitial2026echo3gallery}. EAG-PT~\cite{yang2026eagpt} models only diffuse surfaces and does not recover roughness or metallicity. Our estimates show clean material decompositions even on large scenes, while GS-IR~\cite{liang2024gsir} and GI-GS~\cite{chen2025gigs} bake most scene illumination into the albedo and reconstruct implausible materials.

\subsection{Relighting}
\label{subsec:res-relight}

\begin{table}[t]
\centering
        \vspace{-2mm}
\caption{\textbf{Relighting on synthetic scenes}: Moving-bulb relighting on the synthetic scenes from~\cite{resources16} and~\cite{physicl2026} (182 frames per scene). We fit one brightness gain per scene and mask the bulb pixels.}
\label{tab:relight_synthetic}
\resizebox{\columnwidth}{!}{%
\begin{tabular}{l*{4}{c}}
    \toprule
    Method                              & PSNR $\uparrow$       & SSIM $\uparrow$       & LPIPS $\downarrow$    & FLIP~\cite{andersson2020flip} $\downarrow$ \\
    \midrule
    FIPT~\cite{wu2023fipt}               & \secondcell{25.39}     & \secondcell{0.868}     & \secondcell{0.215}     & \secondcell{0.146} \\
    IRIS~\cite{lin2025iris}              & \thirdcell{23.69}      & \thirdcell{0.858}      & \thirdcell{0.235}      & 0.185 \\
    IIF~\cite{kocsis2025iif}             & 23.07                 & 0.852                 & 0.264                 & 0.216 \\
    \midrule
    EAG-PT~\cite{yang2026eagpt}          & 23.58                 & 0.828                 & 0.313                 & \thirdcell{0.153} \\
    \midrule
    Ours                                & \bestcell{26.26}       & \bestcell{0.899}       & \bestcell{0.149}       & \bestcell{0.139} \\
    \bottomrule
\end{tabular}%

}

\end{table}

\begin{table}[t]
\centering
\caption{
\textbf{Ablation of the material-part segmentation} on 4 synthetic scenes from~\cite{resources16}. Region precision, mixing, and missing are pixel fractions in \% that sum to 100. Mask Exp.\ (mask expansion) marks stages that add masks for pixels without an initial mask.
}
\resizebox{\columnwidth}{!}{%
\begin{tabular}{lcccc}
    \toprule
    Method & Region prec.\ $\uparrow$ & Mixing $\downarrow$ & Mask Exp. & Missing $\downarrow$ \\
    \midrule
    CropFormer~\cite{qi2023cropformer} only  & 75.00 & 22.49 & - & 2.52 \\
    + VLM        & 80.81 & 16.67 & $\times$ & 2.52 \\
    + parent-crop grounding                  & 81.22 & 16.26 & $\times$ & 2.52 \\
    + RGB-X roughness hint                   & \thirdcell{81.59} & \thirdcell{15.89} & $\times$ & 2.52 \\
    + high-resolution grounding              & \secondcell{82.27} & \bestcell{15.21} & $\times$ & 2.52 \\
    + unlabeled-region pass                  & \bestcell{82.98} & \secondcell{15.37} & \checkmark & \bestcell{1.65} \\
    \bottomrule
\end{tabular}
}
\label{tab:ablation_seg_ladder_fipt}

\end{table}

\cref{tab:relight_synthetic} evaluates moving-bulb relighting on the nine synthetic scenes.
We switch off the original lights and move an emissive sphere along a straight path, first with a fixed camera and then with a moving camera, for 182 frames per scene.
We render the reference sequences in Blender Cycles.
For FIPT, IRIS, and IIF, we bake the estimated materials onto their MonoSDF meshes and render in Cycles with the same camera poses, bulb trajectory, and BRDF as the reference.
EAG-PT uses its native diffuse Gaussian path tracer, and we render our scenes as described in \cref{subsec:render}. We fit one brightness gain per method and scene over the full sequence in linear RGB and mask pixels at the reference bulb.
Our method leads across all reported metrics.

\cref{fig:relighting_qualitative} shows qualitative relightings of our method.
For the environment-map renders, we use window masks from multiple views to remove or shrink Gaussians that occlude the panes, then restrict incoming environment light to the resulting openings.
Sunlight projects the window-frame pattern onto the Physicl~\cite{physicl2026} bathroom floor, local lights illuminate the ScanNet++ backsplash and bathtub surround, and the Echo-3 fireplace casts a warm reflection across the wood floor.

\subsection{Ablations}
\label{subsec:ablation}

\begin{figure*}[tp]
    \centering
    \includegraphics[width=\linewidth]{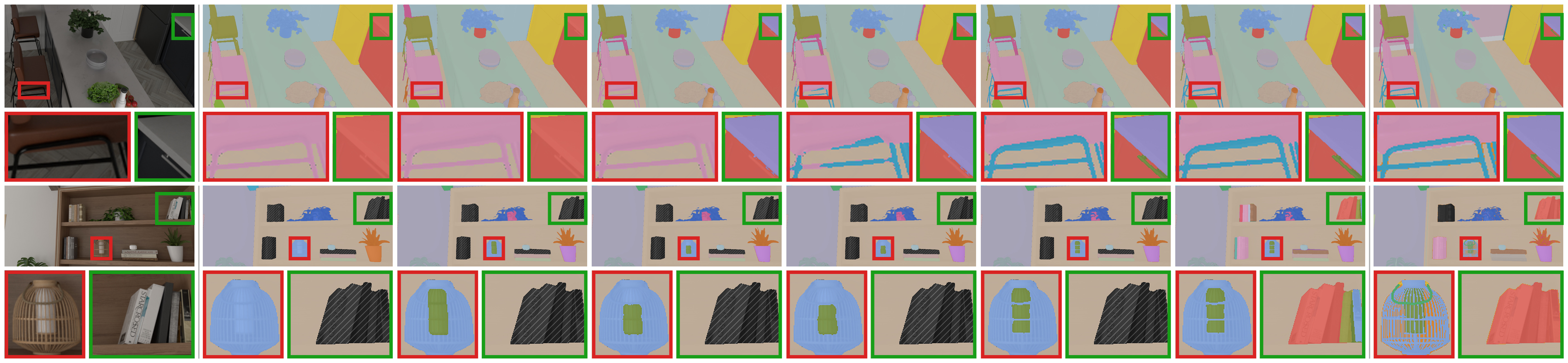}\par
    {\scriptsize\mdseries
    \setlength{\tabcolsep}{0pt}%
    \begin{tabularx}{\linewidth}{@{}*{8}{>{\centering\arraybackslash}X}@{}}
        RGB & CropFormer~\cite{qi2023cropformer} & + VLM audit & + Parent crop &
        + RGB-X hint & + High-res & + Unlabeled pass & GT
    \end{tabularx}\par}
        \vspace{-2mm}
    \caption{\textbf{Ablation of the material-part segmentation}: With only an off-the-shelf segmentation model, we get masks that mix different materials together. With our VLM audit and grounding refinement we obtain better masks for individual materials in the image, and fill in masks the initial pass missed.}
    \label{fig:segmentation_ablation_nfinite}
            \vspace{-4mm}

\end{figure*}

\nbf{Material-part segmentation}
\cref{fig:segmentation_ablation_nfinite} illustrates two ways the initial masks can fail.
The chair seat and frame share a mask and would receive the same material estimate.
The VLM audit identifies parts to split, the roughness hint helps distinguish surface finishes, and grounding on higher-resolution parent crops helps trace the thin frame.
The books on the shelves are missed entirely and require a separate pass over unlabeled pixels.
\cref{tab:ablation_seg_ladder_fipt} measures both errors on the four synthetic scenes from~\cite{resources16}.
For each covered pixel, we compute the fraction of its predicted mask that shares its reference material, defined by roughness and metallicity.
This fraction contributes to region precision, and the remainder counts as mixing.
An uncovered pixel counts entirely as missing.
We average over pixels within each reference region and give all regions equal weight.
Splitting a region into several masks of the same material therefore receives full credit.
The VLM audit gives the largest gain in region precision, and only the unlabeled-region pass reduces missing pixels.

\begin{figure}[tp]
    \centering
    \newcommand{\materialablationrow}[2]{%
        \raisebox{\dimexpr#1\linewidth-.5\height+.5\depth\relax}[0pt][0pt]{%
            \makebox[0.04\linewidth]{\rotatebox{90}{\scriptsize #2}}}}
    \makebox[0pt][l]{\materialablationrow{0.2541}{Roughness}}%
    \materialablationrow{0.0910}{Metallicity}%
    \includegraphics[width=0.96\linewidth]{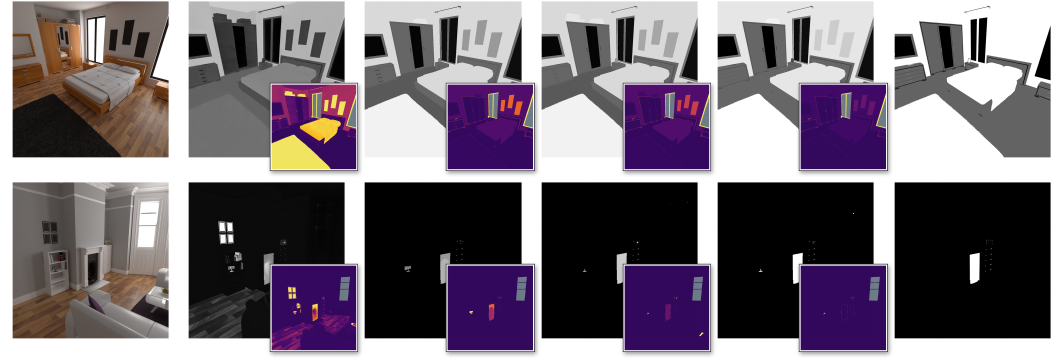}\par
    \hspace*{0.04\linewidth}%
    \begin{minipage}{0.96\linewidth}
        \scriptsize\mdseries
        \setlength{\tabcolsep}{0pt}%
        \renewcommand{\tabularxcolumn}[1]{m{#1}}%
        \begin{tabularx}{\linewidth}{@{}*{6}{>{\centering\arraybackslash}X}@{}}
            RGB & \shortstack{Diffusion\\prior} & \shortstack{+ Whole-\\view VLM} &
            \shortstack{+ Crop\\pairs} & \shortstack{+ Material\\convention} & GT
        \end{tabularx}
    \end{minipage}\par
    \vspace{1pt}
    {\scriptsize Squared error\enspace $0$\,\raisebox{0.3ex}{%
        \includegraphics[width=0.18\linewidth]{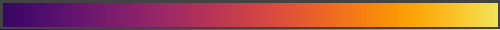}}\,${\geq}0.25$\par}
                \vspace{-3mm}

    \caption{\textbf{Ablation of the VLM material inference.} While the diffusion prior~\cite{sun2025ouroboros} overestimates the glossiness and metallicity of the scene, our VLM-based prior gives estimates with far smaller errors. Providing complementary conditioning further improves estimates. Insets depict per-pixel error.}

    \label{fig:material_inference_ablation_fipt}
\end{figure}

\nbf{Material inference}
In \cref{fig:material_inference_ablation_fipt}, the diffusion prior assigns metallicity to parts of the wood floor and picture frames.
The whole-view query gives the VLM scene context, paired crops connect local appearance to the target region, and the prompt anchors the roughness scale and specifies how to represent mirrors.
The resulting estimates recover the roughness contrast between the bedroom rug and floor and concentrate high metallicity on the fireplace insert.
\cref{tab:ablation_material_fipt} isolates material inference by using reference masks and scoring predictions before fusion.
The whole-view VLM query gives the largest drop in roughness and metallicity error, and crop pairs and the material convention reduce it further.

\nbf{VLM choice}
We select the VLM for each task empirically by comparing candidate models on held-out views of the synthetic scenes from~\cite{resources16}.
To test an open-weights variant, we replace the material VLM with Qwen3.6-27B~\cite{qwen2026qwen36} and keep its inputs and prompt.
It falls behind the closed model, mainly in metallic-region detection, but still improves on the diffusion prior in roughness error, metallicity error, and metal IoU (\cref{tab:ablation_material_fipt}).

\subsection{Limitations}
\label{subsec:discussion}

Material fusion tolerates imperfect geometry, but the quality of the input Gaussian scene still limits relighting.
In particular, incorrect surface normals cause shading artifacts in the relit images.
Material-part segmentation and material inference also require sufficient detail in the rendered views to reason reliably about parts and their materials.
Assigning one roughness and metallicity pair to each region limits our ability to represent gradual changes in finish or localized wear within a surface.
Finally, view selection, material-part segmentation, material inference, and fusion run as four separate stages.
Integrating them into a joint agentic loop is an interesting direction for future work.

\begin{table}[t]
\centering
\vspace{-2mm}
\caption{
\textbf{Ablation of material inference.} We evaluate on four synthetic scenes from~\cite{resources16} using ground-truth instance masks. The open-weights variant uses Qwen3.6-27B~\cite{qwen2026qwen36} with the same inputs and prompt as the \textbf{+ material convention} configuration.
}
\resizebox{\columnwidth}{!}{%
\begin{tabular}{lcccc}
    \toprule
    Method & Rough.\ RMSE $\downarrow$ & Metal.\ RMSE $\downarrow$ & Metal IoU $\uparrow$ & Metal F1 $\uparrow$ \\
    \midrule
    Diffusion prior~\cite{sun2025ouroboros}  & 0.356 & 0.124 & 0.378 & 0.635 \\
    + VLM (whole-view)                  & \thirdcell{0.158} & \thirdcell{0.028} & \thirdcell{0.944} & \thirdcell{0.781} \\
    + segment crop pairs                     & \secondcell{0.156} & \secondcell{0.021} & \secondcell{0.962} & \bestcell{0.796} \\
    + material convention                    & \bestcell{0.141} & \bestcell{0.017} & \bestcell{0.981} & \bestcell{0.796} \\
    \midrule
    \quad w/ open-weights VLM                & 0.172 & 0.058 & 0.506 & 0.581 \\
    \bottomrule
\end{tabular}
}
\vspace{-4mm}
\label{tab:ablation_material_fipt}
\end{table}

\section{Conclusion}
\label{sec:conclusion}

We presented Reason2Relight, which adds physically based materials to existing Gaussian scenes.
Our experiments show that roughness and metallicity, which both diffusion priors and inverse rendering struggle to recover, can be read from appearance by a pretrained VLM once each view is split into parts of a single material.
Because the fusion only needs these per-view estimates, the materials stay accurate on imperfect geometry and carry over to captured scenes without any training.
Even an open-weights VLM improves on the diffusion prior in most metrics, which shows that the approach does not depend on a single closed model.
We believe that frontier VLMs, which improve with every model generation, can turn the growing number of Gaussian scenes into relightable assets.

\clearpage

\ifreview\else \section*{Acknowledgments}
\label{sec:acknowledgments}

This project was funded by the Institute of Media Technology and Experience Design, Huawei. Matthias Nie{\ss}ner was supported by the ERC Consolidator Grant Gen3D (101171131). Additionally, we would like to thank Angela Dai for the video voice-over.
 \fi

\section*{LLM Usage Statement}
\label{sec:llm-usage}

We used Claude Code (Opus 5.5) and OpenAI Codex (GPT-6.1 Sol) as coding and writing assistants.
Under our close supervision, these tools helped implement the method from specifications we wrote and assisted with other coding tasks, including writing and revising the scripts that produce the figures and tables.
They also helped draft the relighting scenarios presented in the paper and supplementary material.
We used these tools to search the literature and to draft and edit portions of the manuscript from detailed outlines we prepared.
We revised the resulting prose ourselves over several rounds.
We did not use these tools to generate images for the paper, create or edit datasets, translate text, develop theoretical models or conceptual frameworks, or formulate or prove mathematical claims.
We reviewed all work produced with LLM assistance and tested the generated code.
We verified every number reported in the paper, all of which came from our evaluation pipeline.
We take full responsibility for the final text, claims, and accompanying artifacts.

{\small
\bibliographystyle{ieeenat_fullname}
\bibliography{11_references}
}

\ifarxiv \clearpage \appendix 
\section{Additional Implementation Details}
\label{sec:supp_impl}

\subsection{View sampling and surfel fitting}
\label{subsec:supp_scene_prep}

\nbf{View sampling}
Fusion can only reconcile inconsistent per-view estimates of a surface if several views observe it.
We greedily select views by the number of new pairs of occupied voxels and viewing azimuths they cover.
This criterion promotes coverage of surfaces from multiple directions.
Candidate cameras stand in free space at typical eye heights and keep a clearance from the geometry.
We reject candidates that are dominated by nearby surfaces or by empty space, because such views give the VLMs too little context to recognize objects.
Because cameras at eye height rarely capture the ceiling, we add an upward-looking pass to cover surfaces near the top of the room.

\nbf{Conversion and normal fitting}
The conversion keeps one surfel per input Gaussian and never densifies, such that the converted scene stays aligned with the input.
Relighting depends more on normals than on color, which is why the MoGe-2 normal term has the largest weight.
The smoothness term compares only nearby surfels with similar orientations, which removes noise on planar surfaces without rounding off edges, and it ignores the sign of the normal, which is ambiguous for a surfel.

\subsection{VLM queries}
\label{subsec:supp_prompts}

\cref{fig:supp_prompt_seg,fig:supp_prompt_mat} show the prompts of $\mathcal V_{\mathrm{seg}}$ and $\mathcal V_{\mathrm{mat}}$.
Each query runs in a fresh session with access limited to its prompt and input images.
This prevents information transfer between queries and excludes access to reference data.

\nbf{Segmentation}
$\mathcal V_{\mathrm{seg}}$ audits all masks of a view in a single query.
The full view shows which parts belong to the same object, and a single query keeps the API cost equivalent at about \$0.03 per view.
The roughness hint is the median of 16 RGB-X~\cite{zeng2024rgbx} samples, which suppresses the variance of individual samples.
The prompt tells the VLM that its absolute values are not calibrated and that only spatial changes that agree with the image indicate a material boundary.
Because the promptable segmenter sees only the plain RGB crop, the prompt asks for queries that describe visible appearance, the owning object, and the location of a part, and forbids negations such as ``without''.

\nbf{Material inference}
To ground roughness estimates in the observed surface finish, the prompt defines the endpoints of the roughness scale and gives visual cues such as reflection sharpness and highlight tint.

\subsection{Material fusion and rendering}
\label{subsec:supp_render}

\nbf{Fusion}
We store albedo, roughness, and metallicity directly as Gaussian attributes and project them back to $[0,1]$ after every update.
A sigmoid would have vanishing gradients at 0 and 1, which are common values for metallicity and for mirrors.
For the first 500 of 3{,}000 updates, we hold the leveling maps at the identity and fit the attributes to the raw targets.
Subsequent updates allow the leveling maps to absorb differences between views.
Geometry and normals stay fixed throughout.

\nbf{Path tracing}
For each pixel, we rasterize the fused scene to obtain the first surface point, its normal, and the material values optimized during fusion.
PTIR-GS~\cite{zhu2026ptirgs} traces all shadow and bounce rays from there.
The moving-bulb benchmark uses 64 samples per pixel and six bounces, and the figures use 1024 samples per pixel and eight bounces, all denoised with OIDN~\cite{afra2026oidn}.

\nbf{Environment maps}
Environment light enters only through windows: a path receives environment radiance only if it leaves the room through a window pane.
In the Echo-3 scenes, Gaussians block the windows.
We let $\mathcal V_{\mathrm{mat}}$ label windows in each view, vote the labels onto the Gaussians, fit one plane per window, and remove the Gaussians in front of the pane that most observing views see as open, while keeping frames and mullions.

\begin{table*}[t]
\centering
\caption{
\textbf{Choice of VLM for segmentation and material inference.} Scores were computed on the held-out views of the synthetic scenes from~\cite{resources16} and \cref{tab:ablation_material_fipt}. Cost is the API-equivalent per view at list prices at time of submission.
}
\label{tab:ablation_vlm_choice}
\resizebox{\textwidth}{!}{%
\begin{tabular}{l*{8}{c}}
    \toprule
    & \multicolumn{4}{c}{Material-Part Segmentation} & \multicolumn{4}{c}{Material Inference} \\
    \cmidrule(lr){2-5}\cmidrule(lr){6-9}
    VLM & Region prec.\ $\uparrow$ & Mixing $\downarrow$ & Missing $\downarrow$ & \$/view $\downarrow$ & Rough.\ RMSE $\downarrow$ & Metal IoU $\uparrow$ & Metal F1 $\uparrow$ & \$/view $\downarrow$ \\
    \midrule
    GPT-6.1 Terra~\cite{openai2026gpt61terra}    & \secondcell{82.27} & \secondcell{15.21} & 2.52 & \bestcell{0.027}   & 0.150              & 0.831              & 0.769              & \bestcell{0.051}   \\
    GPT-6.1 Sol~\cite{openai2026gpt61sol}        & \bestcell{83.57}   & \bestcell{13.91}   & 2.52 & \secondcell{0.078} & \secondcell{0.142} & \secondcell{0.901} & \secondcell{0.780} & \secondcell{0.134} \\
    Claude Opus 5.5~\cite{anthropic2026opus}     & 82.20              & 15.28              & 2.52 & 0.298              & \bestcell{0.141}   & \bestcell{0.981}   & \bestcell{0.796}   & 0.535              \\
    Qwen3.6-27B~\cite{qwen2026qwen36}            & 78.76              & 18.73              & 2.52 & local              & 0.172              & 0.506              & 0.581              & local              \\
    \bottomrule
\end{tabular}
}
\end{table*}

\section{Experimental setup}
\label{sec:supp_setup}

\nbf{Synthetic scenes}
We use the bathroom, bedroom, kitchen, and living room from~\cite{resources16}.
We use five Physicl~\cite{physicl2026} scenes, one per room type.
\begin{itemize}[nosep,leftmargin=*]
    \footnotesize
    \item \mbox{\texttt{BATHROOM-LS-MEA\_495-UN}}
    \item \mbox{\texttt{BEDROOM-LS-MEA\_636-UN}}
    \item \mbox{\texttt{KITCHEN-LS-MEA\_1869-UN}}
    \item \mbox{\texttt{LIVINGROOM-LS-MEA\_308-UN}}
    \item \mbox{\texttt{OFFICE-LS-MEA\_9204-UN}}
\end{itemize}
To define the reference material maps exactly, we reduce every material to a principled BSDF with base color, roughness, and metallicity.
In the Physicl scenes, emissive window panes replace the sky and sun.
We render 200 training and 20 held-out views per scene with Cycles at $1024\times1024$ pixels, with cameras chosen by greedy coverage.
For the moving-bulb sequences, we switch off all original emitters and add a spherical light whose radius scales with the room.
It travels along the longest straight segment that keeps it clear of the geometry and visible, for 91 frames with a fixed camera and 91 frames with an orbiting camera.

\nbf{Baselines}
\label{subsec:supp_baselines}
To isolate differences in inverse rendering, we provide each baseline with the same inputs as our method wherever the baseline supports them.
FIPT, IRIS, and IIF share one MonoSDF mesh per scene, reconstructed with MoGe-2 depth and normal cues.
IRIS receives our Marigold~V2 albedo, and IIF receives our albedo, VLM roughness and metallicity, and per-view masks; we report IIF after inverse path tracing.
FIPT receives 8-bit images, linearized with the inverse sRGB curve, and the emitters estimated by IRIS.
GS-IR and GI-GS optimize materials and their own normals on frozen geometry from one shared Gaussian reconstruction with the same MoGe-2 cues, and both model lighting as one distant environment map.
EAG-PT uses MoGe-2 normals and emitter masks from regions that $\mathcal V_{\mathrm{mat}}$ describes as light sources.
For the moving-bulb benchmark, we bake the materials of the mesh-based baselines onto their meshes and use the reference BSDF, cameras, bulb, and Cycles settings.
This limits differences from the reference to materials and geometry.
EAG-PT uses its own diffuse path tracer.

\nbf{Metrics}
We align albedo per view and color channel by the ratio of the mean reference to the mean prediction and score it in linear space.
Mirror pixels are excluded from the albedo scores, since a mirror's appearance comes from its reflections rather than its albedo.
For relighting, the brightness gain is the median of the per-pixel log ratio between reference and prediction in linear HDR, which is robust to highlights and outliers.
To prevent the bright bulb and its highlights from dominating the image metrics, we tone-map both sequences with Reinhard's operator and the sRGB curve before scoring.
The material-inference ablation (\cref{tab:ablation_material_fipt}) scores the per-view VLM estimates on reference instance masks at full resolution before fusion, pooled over all views.

\section{Choice of VLM}
\label{sec:supp_vlm_choice}

\cref{tab:ablation_vlm_choice} compares candidate VLMs for both tasks on the scenes from~\cite{resources16}.
For segmentation, the three closed models are within 1.4 points of one another in region precision.
We use GPT-6.1 Terra because its per-view cost is approximately one-third of GPT-6.1 Sol's and one-tenth of Claude Opus 5.5's.
For material inference, Opus 5.5 gives the lowest roughness error and by far the best metal detection, with a metal IoU of 0.981 against 0.901 for Sol.
Because missed or spurious metal detections have the largest effect on relit appearance, we use Claude Opus 5.5 despite its approximately fourfold cost relative to GPT-6.1 Sol.
The open-weights Qwen3.6-27B runs locally at no API cost and reaches a roughness error of 0.172 against 0.141--0.150, but it detects metal far less reliably.

\section{Additional results}
\label{sec:supp_results}

\subsection{Qualitative material comparisons}
\label{subsec:supp_materials_all}
\cref{fig:supp_materials_gaussian} adds GS-IR, GI-GS, and EAG-PT to the comparison of \cref{fig:materials_qualitative}, with \ifarxiv one view\else three views\fi{} each of the four Physicl scenes; EAG-PT estimates albedo only.
\cref{fig:supp_materials_scannetpp_mesh,fig:supp_materials_scannetpp_gaussian} extend \cref{fig:materials_scannetpp} to \ifarxiv one view\else two views\fi{} each of a kitchen, a bathroom, and a bedroom.

\subsection{Relighting comparison}
\label{subsec:supp_relight}
\cref{fig:supp_relighting_physicl,fig:supp_relighting_scannetpp} compare the Physicl and ScanNet++ relightings of \cref{fig:relighting_qualitative} with FIPT, IRIS, and IIF under identical lights.
\cref{fig:supp_relighting_physicl_gaussian,fig:supp_relighting_scannetpp_gaussian} show the same views and lights with EAG-PT, GS-IR, and GI-GS.
\cref{fig:supp_relighting_echo3_apartment,fig:supp_relighting_echo3_fireplace} compare our Echo-3 relightings with the same Gaussian baselines.
All Gaussian baselines are rendered with our renderer through their own reconstructions.
Each relighting figure shows \ifarxiv four\else nine\fi{} view--light combinations.

In addition, we highly encourage the reader to watch the supplementary video, where we show dynamic relighting results. 

\subsection{Perceptual evaluation with a VLM judge}
\label{subsec:supp_perceptual}
In the absence of reference relightings for real scenes, we ask a VLM to select the most realistic relit image~\cite{wu2024gpteval3d,liang2025diffusionrenderer}.

\nbf{Setup}
We relight 21 views of seven scenes from Physicl, ScanNet++, and Echo-3 with 37 setups of bulbs or environment maps.
We render the mesh-based baselines in Cycles using their baked materials and render the Gaussian-based baselines with our renderer using their own reconstructions.
The comparisons isolate differences in materials and geometry.
To prevent brightness from determining the comparison, we match each baseline's median luminance to our result.
We also show a reference image of the same view under its original lighting.
Each screen shows our method and the three baselines of one family, labeled only A--D.
The judge is Claude Opus 5.5 with the prompt in \cref{fig:supp_prompt_judge}, in a fresh session per query.

\nbf{Bias controls}
To mitigate positional bias in VLM judgments~\cite{chen2024mllmasajudge}, we present each screen in all four cyclic orders.
We also compare each pair of methods in both orders and allow a tie.
The judge picks the same method in all four orders on 91\% of the screens and the same winner in both orders on 93\% of the pairs, and it answers ``tie'' whenever it sees the same image twice.

\nbf{Results}
The VLM judge selects our relighting most often on Physicl, ScanNet++, and Echo-3 (\cref{tab:supp_perceptual_vlm}).
\begin{table}[H]
\centering
\caption{\textbf{VLM-judged relighting realism.} Best-of-four reports selection rates within each method family. Pairwise reports our win rate against each baseline. Brackets show 95\% confidence intervals.}
\label{tab:supp_perceptual_vlm}
\resizebox{\columnwidth}{!}{%
\begin{tabular}{l*{5}{c}}
    \toprule
                                        & \multicolumn{4}{c}{Best-of-four (\%)}                                              & Ours wins \\
    \cmidrule(lr){2-5}
    Method                              & Physicl       & ScanNet++     & Echo-3        & All                               & pairwise (\%) \\
    \midrule
    FIPT~\cite{wu2023fipt}               & 0.0           & 2.8           & --            & 1.1 {\scriptsize[0.0, 3.3]}        & 93.3 {\scriptsize[80.0, 100]} \\
    IRIS~\cite{lin2025iris}              & 0.0           & 5.6           & --            & 2.2 {\scriptsize[0.0, 6.7]}        & 94.4 {\scriptsize[83.3, 100]} \\
    IIF~\cite{kocsis2025iif}             & 0.0           & 0.0           & --            & 0.0                               & 100 \\
    Ours                                & \bestcell{100} & \bestcell{91.7} & --          & \bestcell{96.7} {\scriptsize[90.0, 100]} & -- \\
    \midrule
    EAG-PT~\cite{yang2026eagpt}          & 0.0           & 0.0           & 32.1          & 9.2 {\scriptsize[4.8, 12.9]}      & 90.4 {\scriptsize[87.1, 94.4]} \\
    GS-IR~\cite{liang2024gsir}           & 0.0           & 0.0           & 0.0           & 0.0                               & 100 \\
    GI-GS~\cite{chen2025gigs}            & 0.0           & 0.0           & 0.0           & 0.0                               & 100 \\
    Ours                                & \bestcell{100} & \bestcell{100} & \bestcell{67.9} & \bestcell{90.8} {\scriptsize[87.1, 95.2]} & -- \\
    \bottomrule
\end{tabular}%
}
\end{table}

\subsection{User study}
\label{subsec:supp_user_study}

\nbf{Setup}
Participants see a set of 30 relighting examples from the screens of \cref{subsec:supp_perceptual}, which cover all baselines as well as synthetic and real-world scenes.
Each screen shows the reference image, the four relightings with the same exposure matching, labeled A--D, and one line that names the new light; participants pick the most realistic relighting.
Screens appear in random order, and the positions of the methods are balanced across participants.
Before the first screen, four examples from setups that are not scored explain what to look for: highlights and reflections, sunlight and shadows, artifacts, and details compared with the reference.

\nbf{Results}
\cref{tab:supp_user_study} reports the share of choices per method, averaged over the screens of each scene and then over scenes, with 95\% confidence intervals from resampling participants.
Participants choose our relighting in 84\% of the choices among the mesh-based and in 85\% among the Gaussian-based methods.
As for the VLM judge, the closest scenes are on Echo-3, where EAG-PT receives 37\% of the choices, and on ScanNet++ among the mesh-based methods, where FIPT, IRIS, and IIF together receive 28\%.
\begin{table}[H]
\centering
\caption{\textbf{User study on relighting realism.} Values are the percentages of participant choices for each method within its family. Brackets show 95\% confidence intervals.}
\label{tab:supp_user_study}
\resizebox{\columnwidth}{!}{%
\begin{tabular}{l*{4}{c}}
    \toprule
    Method                              & Physicl         & ScanNet++       & Echo-3          & All \\
    \midrule
    FIPT~\cite{wu2023fipt}               & 4.4             & 9.2             & --              & 6.3 {\scriptsize[2.6, 10.4]} \\
    IRIS~\cite{lin2025iris}              & 1.8             & 11.0            & --              & 5.4 {\scriptsize[2.6, 8.4]} \\
    IIF~\cite{kocsis2025iif}             & 2.0             & 7.9             & --              & 4.4 {\scriptsize[1.8, 7.4]} \\
    Ours                                & \bestcell{91.8} & \bestcell{71.9} & --              & \bestcell{83.9} {\scriptsize[77.4, 90.0]} \\
    \midrule
    EAG-PT~\cite{yang2026eagpt}          & 0.6             & 12.3            & 36.8            & 14.3 {\scriptsize[9.8, 18.9]} \\
    GS-IR~\cite{liang2024gsir}           & 0.0             & 0.0             & 0.0             & 0.0 \\
    GI-GS~\cite{chen2025gigs}            & 0.0             & 2.2             & 0.0             & 0.6 {\scriptsize[0.0, 1.9]} \\
    Ours                                & \bestcell{99.4} & \bestcell{85.5} & \bestcell{63.2} & \bestcell{85.1} {\scriptsize[79.9, 90.0]} \\
    \bottomrule
\end{tabular}%
}
\end{table}

\subsection{Per-scene material results}
\label{subsec:supp_per_scene}
\cref{tab:supp_materials_resources16,tab:supp_materials_physicl} break down the material estimation results in \cref{tab:mat_synthetic} by scene.
\begin{table}[H]
\centering
\caption{\textbf{Material estimation by scene on Bitterli's synthetic scenes}~\cite{resources16}. {\setlength{\fboxsep}{1pt}\colorbox{tablebest}{\textbf{Best}}, \colorbox{tablesecond}{second}, and \colorbox{tablethird}{third}} results are highlighted per metric and scene. EAG-PT reports albedo only.}
\label{tab:supp_materials_resources16}
\resizebox{\columnwidth}{!}{%
\begin{tabular}{l*{7}{c}}
    \toprule
    & \multicolumn{3}{c}{Albedo} & Rough. & \multicolumn{3}{c}{Metal.} \\
    \cmidrule(lr){2-4}\cmidrule(lr){5-5}\cmidrule(lr){6-8}
    Method & PSNR $\uparrow$ & SSIM $\uparrow$ & LPIPS $\downarrow$ & RMSE $\downarrow$ & RMSE $\downarrow$ & IoU $\uparrow$ & F1 $\uparrow$ \\
    \midrule
    \multicolumn{8}{l}{\emph{Bathroom}} \\
    FIPT     & 17.02 & 0.692 & 0.320 & 0.217 & 0.336 & 0.140 & 0.110 \\
    IRIS     & \thirdcell{17.19} & \thirdcell{0.715} & \thirdcell{0.212} & \secondcell{0.130} & \thirdcell{0.215} & \thirdcell{0.611} & \thirdcell{0.147} \\
    IIF      & \secondcell{18.43} & \secondcell{0.782} & \secondcell{0.174} & \thirdcell{0.179} & \secondcell{0.036} & \secondcell{0.949} & \secondcell{0.840} \\
    GS-IR    & 14.06 & 0.667 & 0.356 & 0.303 & 0.379 & 0.060 & 0.041 \\
    GI-GS    & 14.22 & 0.702 & 0.308 & 0.309 & 0.417 & 0.054 & 0.031 \\
    EAG-PT   & 16.56 & 0.616 & 0.347 & -- & -- & -- & -- \\
    Ours     & \bestcell{20.72} & \bestcell{0.825} & \bestcell{0.147} & \bestcell{0.127} & \bestcell{0.028} & \bestcell{0.968} & \bestcell{0.981} \\
    \midrule
    \multicolumn{8}{l}{\emph{Bedroom}} \\
    FIPT     & \secondcell{24.63} & 0.802 & 0.339 & \secondcell{0.105} & \thirdcell{0.059} & \thirdcell{0.327} & 0.161 \\
    IRIS     & 21.68 & 0.833 & 0.212 & \thirdcell{0.111} & 0.061 & 0.269 & 0.161 \\
    IIF      & \thirdcell{24.45} & \thirdcell{0.880} & \secondcell{0.148} & 0.252 & \secondcell{0.048} & \secondcell{0.375} & \secondcell{0.348} \\
    GS-IR    & 16.11 & 0.756 & 0.414 & 0.247 & 0.272 & 0.033 & 0.197 \\
    GI-GS    & 15.93 & 0.779 & 0.382 & 0.265 & 0.300 & 0.023 & \thirdcell{0.221} \\
    EAG-PT   & 22.96 & \secondcell{0.883} & \thirdcell{0.198} & -- & -- & -- & -- \\
    Ours     & \bestcell{27.60} & \bestcell{0.933} & \bestcell{0.094} & \bestcell{0.103} & \bestcell{0.038} & \bestcell{0.767} & \bestcell{0.462} \\
    \midrule
    \multicolumn{8}{l}{\emph{Kitchen}} \\
    FIPT     & \bestcell{21.91} & 0.828 & 0.269 & \bestcell{0.109} & 0.077 & \thirdcell{0.648} & \thirdcell{0.358} \\
    IRIS     & 21.03 & \thirdcell{0.838} & \secondcell{0.234} & \secondcell{0.125} & \thirdcell{0.059} & 0.332 & 0.080 \\
    IIF      & 16.73 & \secondcell{0.853} & \thirdcell{0.258} & 0.401 & \secondcell{0.029} & \bestcell{0.836} & \secondcell{0.524} \\
    GS-IR    & 12.83 & 0.664 & 0.496 & 0.352 & 0.205 & 0.069 & 0.292 \\
    GI-GS    & 13.04 & 0.718 & 0.418 & 0.346 & 0.177 & 0.096 & 0.300 \\
    EAG-PT   & \thirdcell{21.36} & 0.822 & 0.262 & -- & -- & -- & -- \\
    Ours     & \secondcell{21.49} & \bestcell{0.901} & \bestcell{0.180} & \thirdcell{0.186} & \bestcell{0.028} & \secondcell{0.806} & \bestcell{0.700} \\
    \midrule
    \multicolumn{8}{l}{\emph{Living room}} \\
    FIPT     & \secondcell{22.58} & \secondcell{0.885} & \secondcell{0.160} & \secondcell{0.279} & 0.062 & 0.000 & 0.000 \\
    IRIS     & \thirdcell{20.35} & 0.829 & \thirdcell{0.170} & \thirdcell{0.303} & \thirdcell{0.055} & 0.000 & 0.000 \\
    IIF      & 17.97 & \thirdcell{0.852} & 0.195 & 0.346 & \secondcell{0.031} & \secondcell{0.268} & \secondcell{0.606} \\
    GS-IR    & 14.60 & 0.728 & 0.404 & 0.382 & 0.222 & 0.060 & 0.362 \\
    GI-GS    & 14.52 & 0.740 & 0.372 & 0.394 & 0.185 & \thirdcell{0.115} & \thirdcell{0.377} \\
    EAG-PT   & 18.79 & 0.825 & 0.254 & -- & -- & -- & -- \\
    Ours     & \bestcell{23.63} & \bestcell{0.926} & \bestcell{0.096} & \bestcell{0.124} & \bestcell{0.022} & \bestcell{0.950} & \bestcell{0.800} \\
    \bottomrule
\end{tabular}%
}
\end{table}

\ifarxiv\else
    \begin{table}[H]
        \centering
\caption{\textbf{Material estimation by scene on Physicl}~\cite{physicl2026}. EAG-PT reports albedo only.}
\label{tab:supp_materials_physicl}
\resizebox{\linewidth}{!}{%
\begin{tabular}{l*{7}{c}}
    \toprule
    & \multicolumn{3}{c}{Albedo} & Rough. & \multicolumn{3}{c}{Metal.} \\
    \cmidrule(lr){2-4}\cmidrule(lr){5-5}\cmidrule(lr){6-8}
    Method & PSNR $\uparrow$ & SSIM $\uparrow$ & LPIPS $\downarrow$ & RMSE $\downarrow$ & RMSE $\downarrow$ & IoU $\uparrow$ & F1 $\uparrow$ \\
    \midrule
    \multicolumn{8}{l}{\emph{Bathroom}} \\
    FIPT     & \secondcell{21.76} & 0.818 & 0.266 & \secondcell{0.299} & \thirdcell{0.083} & \thirdcell{0.165} & 0.000 \\
    IRIS     & 20.13 & 0.779 & \thirdcell{0.263} & \thirdcell{0.338} & 0.088 & 0.110 & 0.000 \\
    IIF      & 20.23 & \secondcell{0.841} & \secondcell{0.244} & 0.383 & \secondcell{0.062} & \secondcell{0.537} & \secondcell{0.256} \\
    GS-IR    & 15.38 & 0.733 & 0.405 & 0.482 & 0.291 & 0.006 & 0.085 \\
    GI-GS    & 14.66 & 0.731 & 0.378 & 0.490 & 0.240 & 0.013 & \thirdcell{0.190} \\
    EAG-PT   & \thirdcell{20.81} & \thirdcell{0.823} & 0.272 & -- & -- & -- & -- \\
    Ours     & \bestcell{25.06} & \bestcell{0.905} & \bestcell{0.139} & \bestcell{0.218} & \bestcell{0.044} & \bestcell{0.686} & \bestcell{0.559} \\
    \midrule
    \multicolumn{8}{l}{\emph{Bedroom}} \\
    FIPT     & \secondcell{24.04} & \thirdcell{0.806} & \secondcell{0.285} & 0.318 & \thirdcell{0.066} & \thirdcell{0.293} & 0.000 \\
    IRIS     & 18.63 & 0.780 & 0.381 & 0.331 & 0.081 & 0.000 & 0.000 \\
    IIF      & 17.98 & \secondcell{0.815} & \thirdcell{0.321} & 0.432 & \secondcell{0.061} & \secondcell{0.661} & \secondcell{0.194} \\
    GS-IR    & 14.64 & 0.673 & 0.506 & \secondcell{0.297} & 0.239 & 0.050 & 0.000 \\
    GI-GS    & 14.61 & 0.680 & 0.457 & \thirdcell{0.305} & 0.203 & 0.065 & \thirdcell{0.043} \\
    EAG-PT   & \thirdcell{21.20} & 0.773 & 0.362 & -- & -- & -- & -- \\
    Ours     & \bestcell{25.30} & \bestcell{0.857} & \bestcell{0.254} & \bestcell{0.158} & \bestcell{0.048} & \bestcell{0.803} & \bestcell{0.200} \\
    \midrule
    \multicolumn{8}{l}{\emph{Kitchen}} \\
    FIPT     & \thirdcell{22.13} & \thirdcell{0.757} & 0.273 & \bestcell{0.170} & \thirdcell{0.062} & 0.000 & 0.000 \\
    IRIS     & \secondcell{22.80} & 0.728 & \thirdcell{0.258} & 0.268 & 0.066 & 0.000 & 0.000 \\
    IIF      & 21.13 & \secondcell{0.773} & \secondcell{0.253} & \thirdcell{0.255} & \secondcell{0.051} & \bestcell{0.203} & \thirdcell{0.247} \\
    GS-IR    & 13.99 & 0.600 & 0.480 & 0.355 & 0.208 & 0.028 & 0.236 \\
    GI-GS    & 14.01 & 0.619 & 0.449 & 0.369 & 0.192 & \thirdcell{0.045} & \bestcell{0.314} \\
    EAG-PT   & 20.72 & 0.704 & 0.335 & -- & -- & -- & -- \\
    Ours     & \bestcell{23.64} & \bestcell{0.814} & \bestcell{0.192} & \secondcell{0.215} & \bestcell{0.048} & \secondcell{0.170} & \secondcell{0.250} \\
    \midrule
    \multicolumn{8}{l}{\emph{Living room}} \\
    FIPT     & \thirdcell{20.85} & 0.755 & 0.398 & \secondcell{0.159} & \thirdcell{0.038} & 0.000 & 0.000 \\
    IRIS     & 20.44 & 0.808 & 0.299 & \thirdcell{0.214} & 0.039 & 0.000 & 0.000 \\
    IIF      & 20.36 & \secondcell{0.851} & \secondcell{0.244} & 0.246 & \secondcell{0.037} & \secondcell{0.117} & 0.048 \\
    GS-IR    & 14.57 & 0.664 & 0.533 & 0.278 & 0.209 & 0.002 & \thirdcell{0.068} \\
    GI-GS    & 14.10 & 0.686 & 0.476 & 0.285 & 0.191 & \thirdcell{0.005} & \secondcell{0.082} \\
    EAG-PT   & \bestcell{22.20} & \thirdcell{0.813} & \thirdcell{0.295} & -- & -- & -- & -- \\
    Ours     & \secondcell{22.06} & \bestcell{0.881} & \bestcell{0.160} & \bestcell{0.122} & \bestcell{0.031} & \bestcell{0.193} & \bestcell{0.233} \\
    \midrule
    \multicolumn{8}{l}{\emph{Office}} \\
    FIPT     & \secondcell{21.53} & \thirdcell{0.841} & \thirdcell{0.204} & 0.430 & \bestcell{0.056} & \secondcell{0.094} & 0.000 \\
    IRIS     & 19.74 & 0.796 & 0.229 & \secondcell{0.281} & \secondcell{0.059} & \thirdcell{0.028} & 0.000 \\
    IIF      & 19.58 & \secondcell{0.857} & \secondcell{0.175} & 0.354 & \thirdcell{0.062} & 0.000 & 0.000 \\
    GS-IR    & 15.76 & 0.738 & 0.344 & \thirdcell{0.339} & 0.330 & 0.006 & \thirdcell{0.009} \\
    GI-GS    & 15.08 & 0.705 & 0.354 & 0.352 & 0.265 & 0.004 & \secondcell{0.011} \\
    EAG-PT   & \thirdcell{19.77} & 0.801 & 0.252 & -- & -- & -- & -- \\
    Ours     & \bestcell{23.76} & \bestcell{0.898} & \bestcell{0.113} & \bestcell{0.157} & 0.063 & \bestcell{0.375} & \bestcell{0.435} \\
    \bottomrule
\end{tabular}%
}

    \end{table}
\fi

\clearpage
\begin{figure*}[p]
    \centering
    \ifarxiv
        \begin{minipage}{\columnwidth}
            \captionsetup{type=table}
            \renewcommand{\arraystretch}{0.96}
            
        \end{minipage}\par
        \vspace{8pt}
    \fi
    \begin{minipage}{0.94\linewidth}
    \ifarxiv\captionsetup{type=figure}\fi
    \centering
    \includegraphics[width=\linewidth]{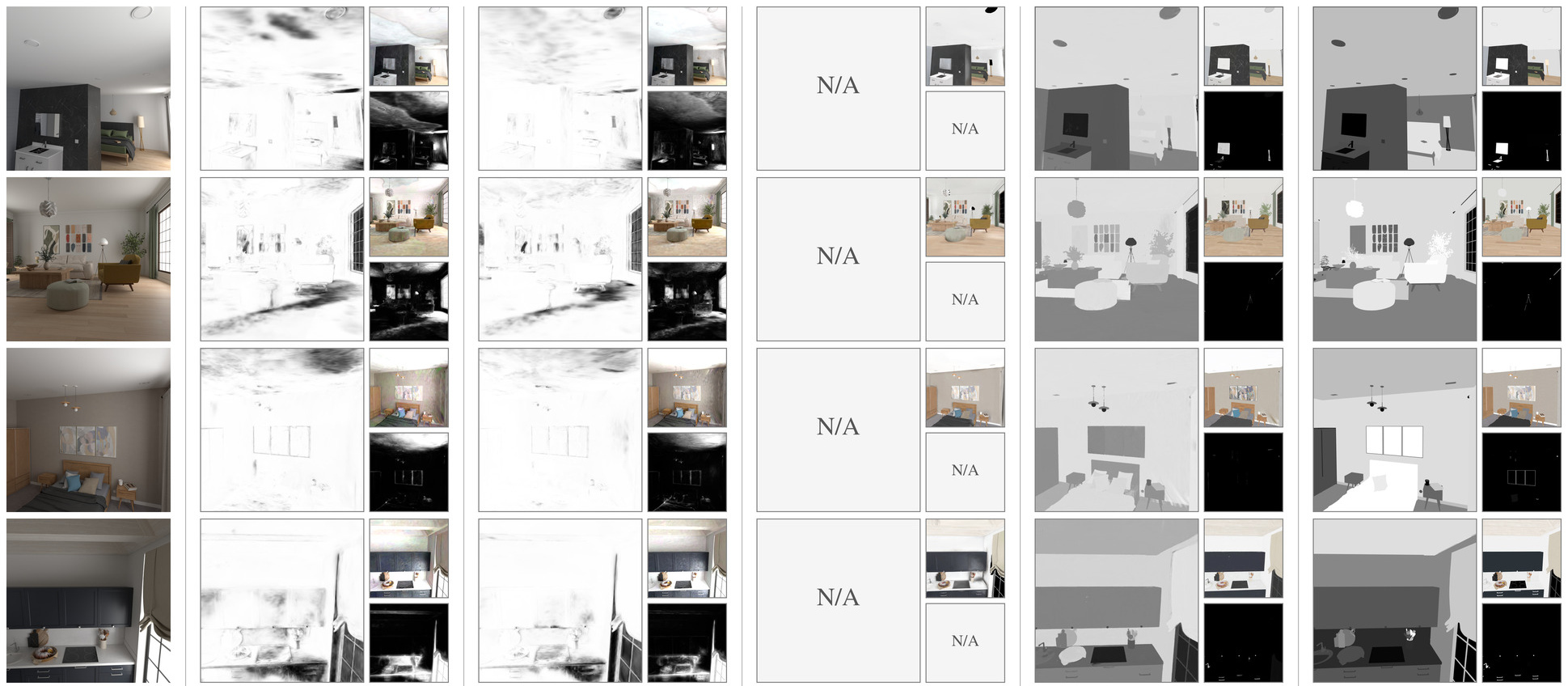}\par
    \vspace{1pt}
    {\footnotesize
    \newcommand{\expandedheading}[2]{\rlap{\hspace{#1\linewidth}\makebox[0pt]{#2}}}
    \makebox[\linewidth]{%
        \expandedheading{0.056460}{RGB}%
        \expandedheading{0.206920}{GS-IR~\cite{liang2024gsir}}%
        \expandedheading{0.384336}{GI-GS~\cite{chen2025gigs}}%
        \expandedheading{0.561753}{EAG-PT~\cite{yang2026eagpt}}%
        \expandedheading{0.739169}{Ours}%
        \expandedheading{0.916585}{GT}%
        \hfill
    }\par}
    \vspace{-2mm}
    \caption{\textbf{Material comparison with Gaussian baselines on Physicl}~\cite{physicl2026}}
    \label{fig:supp_materials_gaussian}
    \end{minipage}
\end{figure*}

\ifarxiv\clearpage\fi
\begin{figure*}[p]
    \centering
    \includegraphics[width=\linewidth]{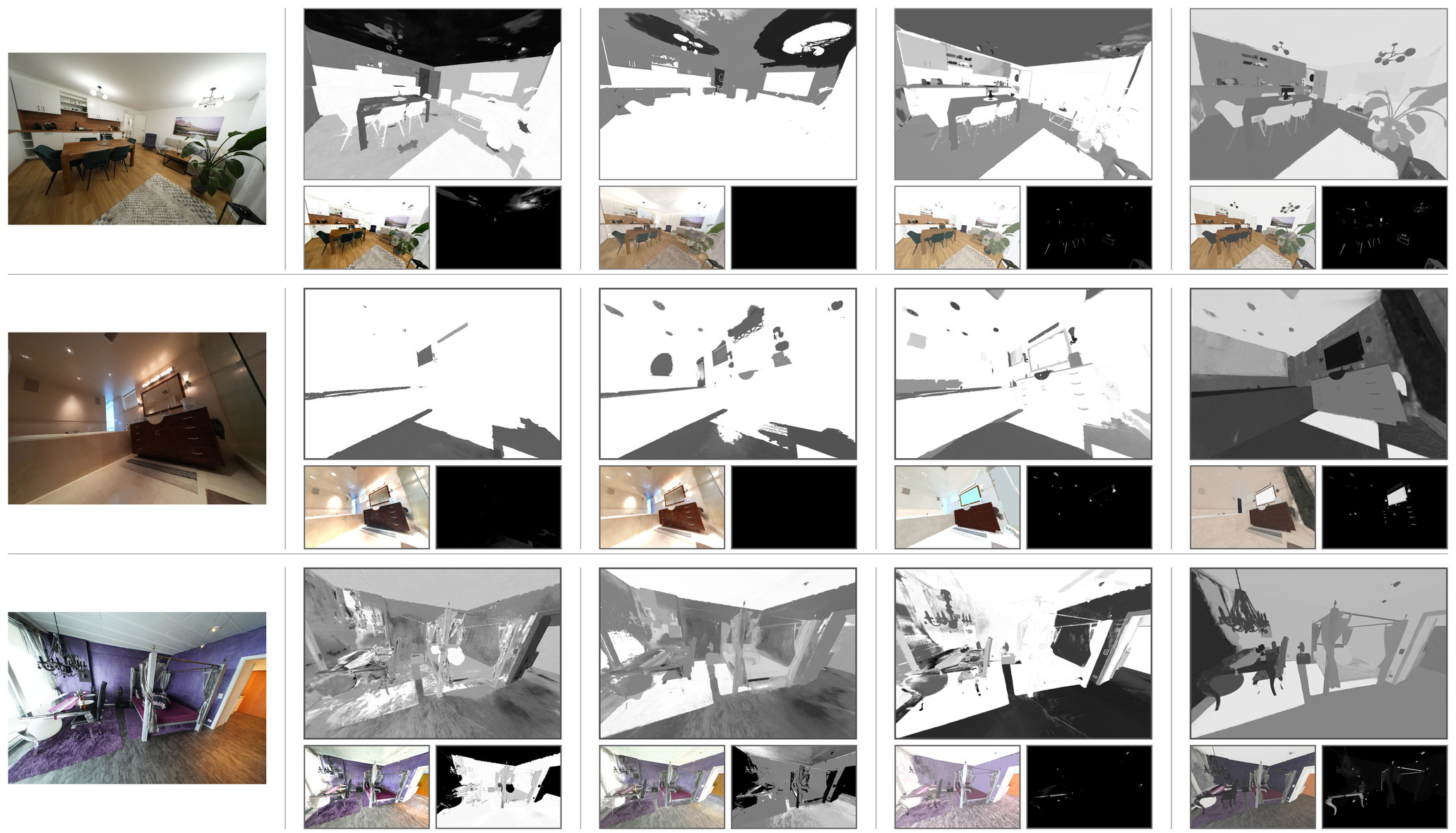}\par
    \vspace{1pt}
    {\footnotesize
    \newcommand{\scannetmeshheading}[2]{\rlap{\hspace{#1\linewidth}\makebox[0pt]{#2}}}
    \makebox[\linewidth]{%
        \scannetmeshheading{0.094249}{RGB}%
        \scannetmeshheading{0.297125}{FIPT~\cite{wu2023fipt}}%
        \scannetmeshheading{0.500000}{IRIS~\cite{lin2025iris}}%
        \scannetmeshheading{0.702875}{IIF~\cite{kocsis2025iif}}%
        \scannetmeshheading{0.905751}{Ours}%
        \hfill
    }\par}
    \vspace{-2mm}
    \caption{\textbf{Material comparison with mesh baselines on ScanNet++}~\cite{yeshwanthliu2023scannetpp}}
    \label{fig:supp_materials_scannetpp_mesh}
\end{figure*}

\begin{figure*}[p]
    \centering
    \includegraphics[width=\linewidth]{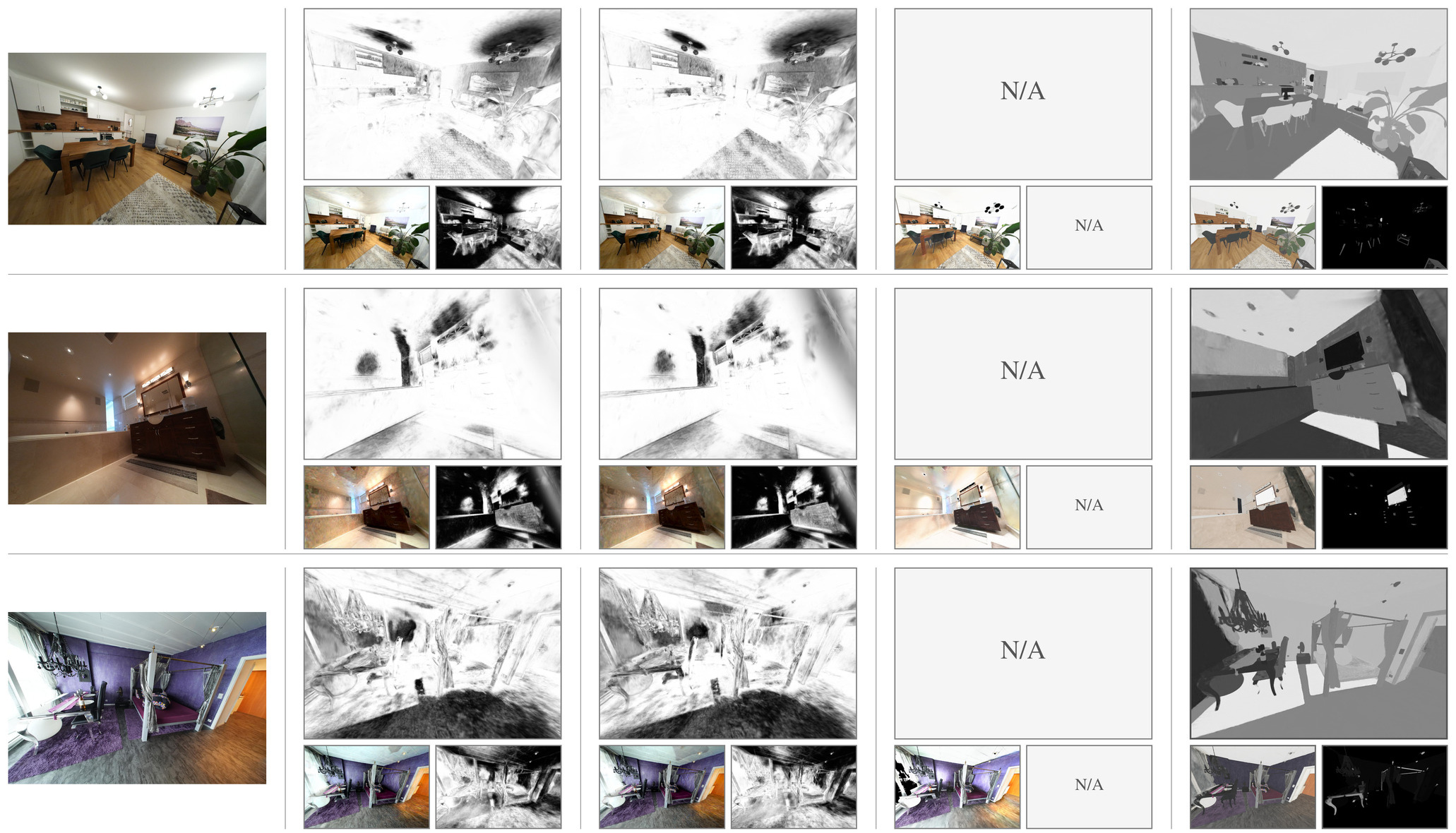}\par
    \vspace{1pt}
    {\footnotesize
    \newcommand{\scannetgaussianheading}[2]{\rlap{\hspace{#1\linewidth}\makebox[0pt]{#2}}}
    \makebox[\linewidth]{%
        \scannetgaussianheading{0.094249}{RGB}%
        \scannetgaussianheading{0.297125}{GS-IR~\cite{liang2024gsir}}%
        \scannetgaussianheading{0.500000}{GI-GS~\cite{chen2025gigs}}%
        \scannetgaussianheading{0.702875}{EAG-PT~\cite{yang2026eagpt}}%
        \scannetgaussianheading{0.905751}{Ours}%
        \hfill
    }\par}
    \vspace{-2mm}
    \caption{\textbf{Material comparison with Gaussian baselines on ScanNet++}~\cite{yeshwanthliu2023scannetpp}}
    \label{fig:supp_materials_scannetpp_gaussian}
\end{figure*}

\ifarxiv\clearpage\fi
\begin{figure*}[p]
    \centering
    \includegraphics[width=\linewidth]{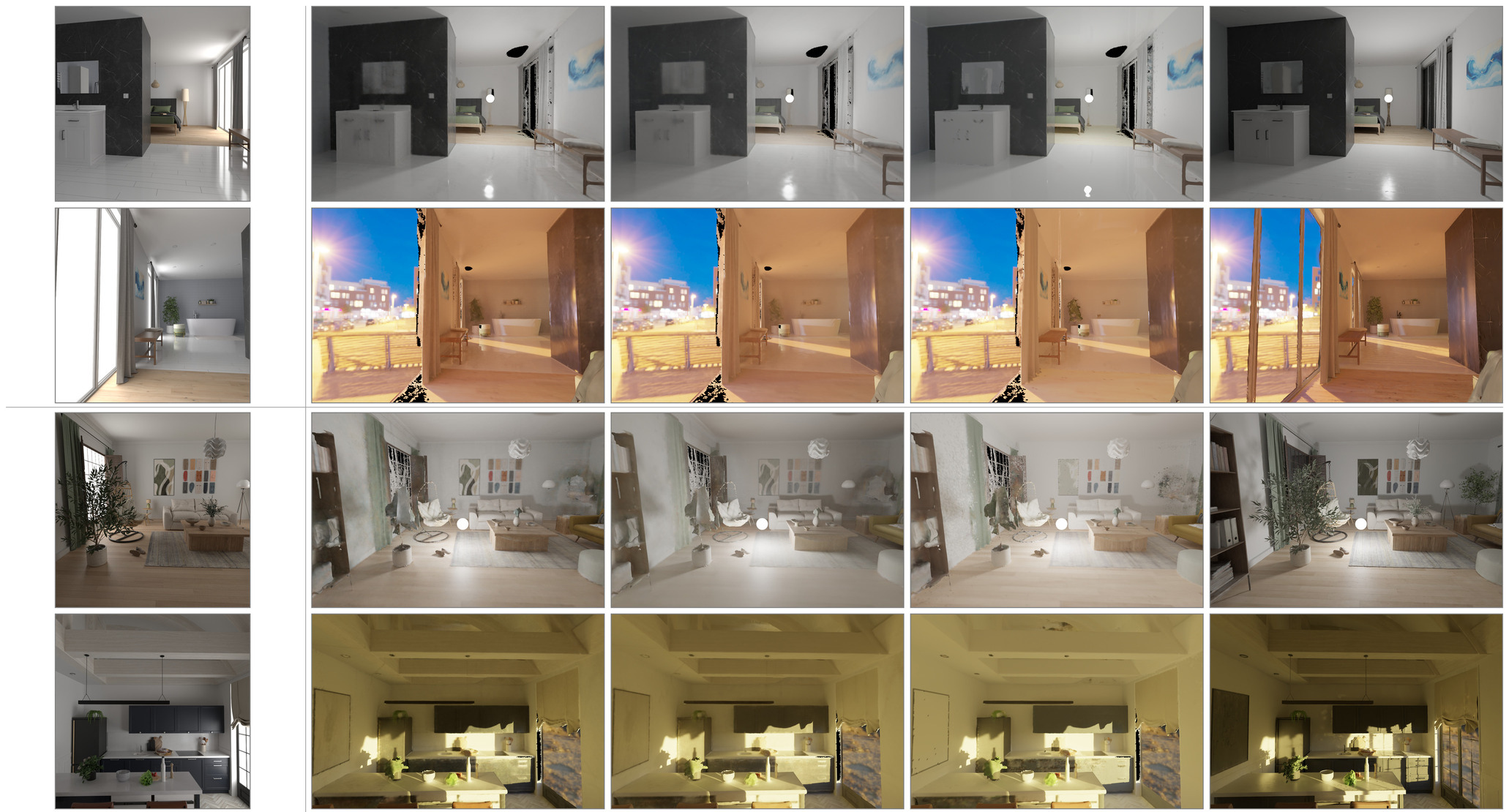}\par
    \vspace{1pt}
    {\footnotesize
    \newcommand{\expandedheading}[2]{\rlap{\hspace{#1\linewidth}\makebox[0pt]{#2}}}
    \makebox[\linewidth]{%
        \expandedheading{0.101178}{RGB}%
        \expandedheading{0.303533}{FIPT~\cite{wu2023fipt}}%
        \expandedheading{0.501963}{IRIS~\cite{lin2025iris}}%
        \expandedheading{0.700393}{IIF~\cite{kocsis2025iif}}%
        \expandedheading{0.898822}{Ours}%
        \hfill
    }\par}
    \vspace{-2mm}
    \caption{\textbf{Relighting comparison with mesh baselines on Physicl}~\cite{physicl2026}}
    \label{fig:supp_relighting_physicl}
\end{figure*}

\begin{figure*}[p]
    \centering
    \includegraphics[width=\linewidth]{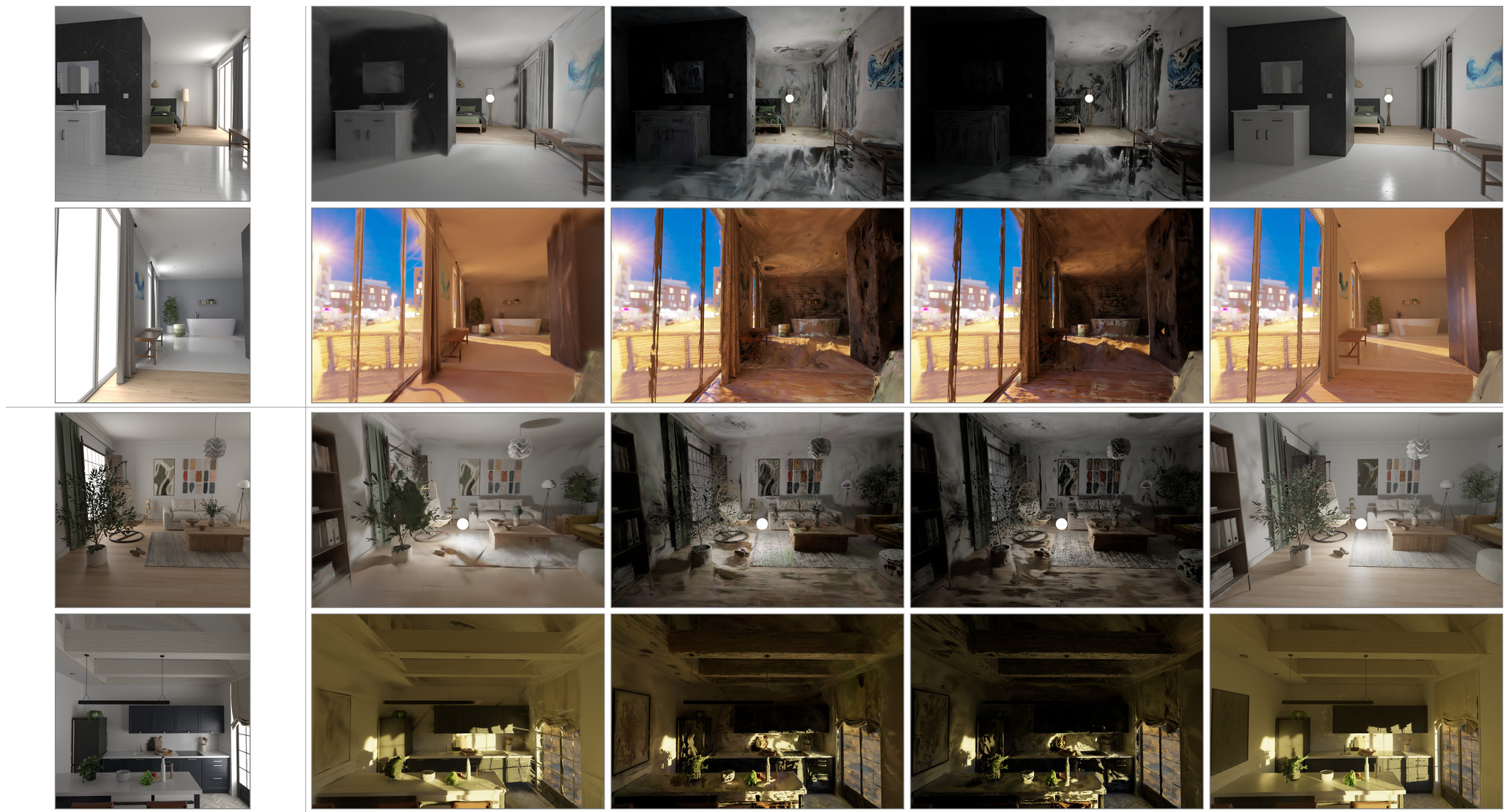}\par
    \vspace{1pt}
    {\footnotesize
    \newcommand{\expandedheading}[2]{\rlap{\hspace{#1\linewidth}\makebox[0pt]{#2}}}
    \makebox[\linewidth]{%
        \expandedheading{0.101178}{RGB}%
        \expandedheading{0.303533}{EAG-PT~\cite{yang2026eagpt}}%
        \expandedheading{0.501963}{GS-IR~\cite{liang2024gsir}}%
        \expandedheading{0.700393}{GI-GS~\cite{chen2025gigs}}%
        \expandedheading{0.898822}{Ours}%
        \hfill
    }\par}
    \vspace{-2mm}
    \caption{\textbf{Relighting comparison with Gaussian baselines on Physicl}~\cite{physicl2026}}
    \label{fig:supp_relighting_physicl_gaussian}
\end{figure*}

\ifarxiv\clearpage\fi
\begin{figure*}[p]
    \centering
    \includegraphics[width=\linewidth]{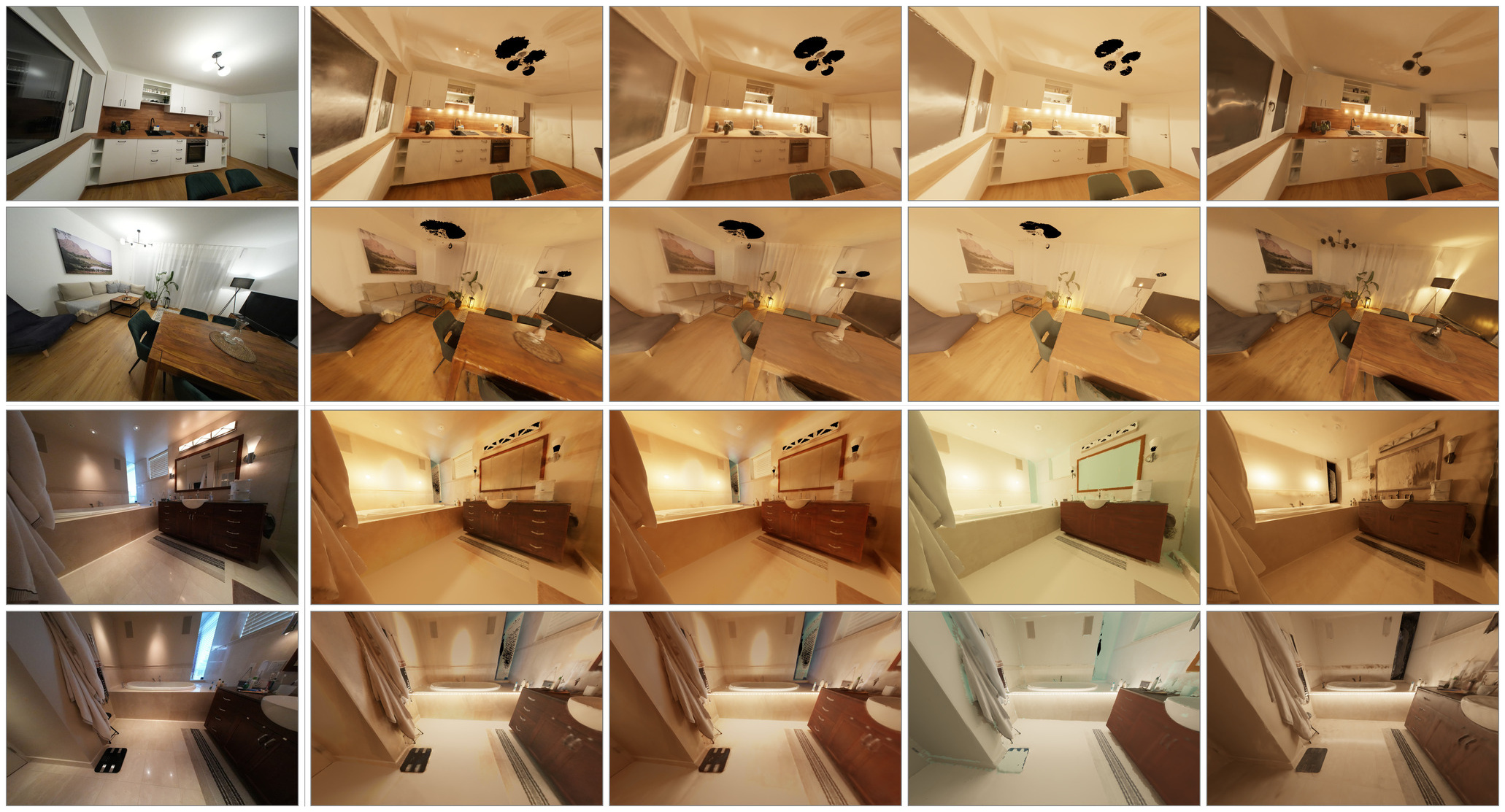}\par
    \vspace{1pt}
    {\footnotesize
    \newcommand{\expandedheading}[2]{\rlap{\hspace{#1\linewidth}\makebox[0pt]{#2}}}
    \makebox[\linewidth]{%
        \expandedheading{0.101178}{RGB}%
        \expandedheading{0.303533}{FIPT~\cite{wu2023fipt}}%
        \expandedheading{0.501963}{IRIS~\cite{lin2025iris}}%
        \expandedheading{0.700393}{IIF~\cite{kocsis2025iif}}%
        \expandedheading{0.898822}{Ours}%
        \hfill
    }\par}
    \vspace{-2mm}
    \caption{\textbf{Relighting comparison with mesh baselines on ScanNet++}~\cite{yeshwanthliu2023scannetpp}}
    \label{fig:supp_relighting_scannetpp}
\end{figure*}

\begin{figure*}[p]
    \centering
    \includegraphics[width=\linewidth]{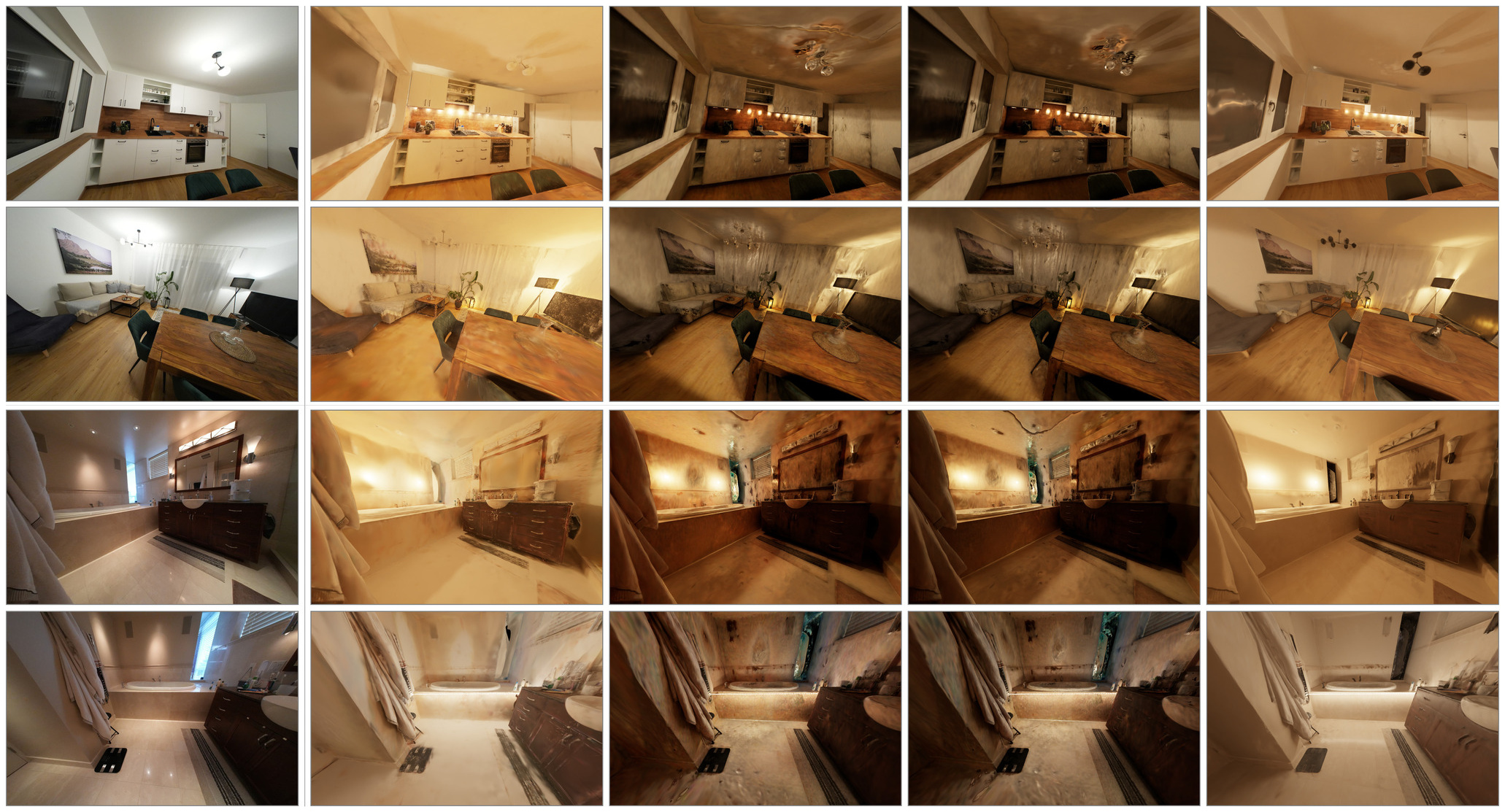}\par
    \vspace{1pt}
    {\footnotesize
    \newcommand{\expandedheading}[2]{\rlap{\hspace{#1\linewidth}\makebox[0pt]{#2}}}
    \makebox[\linewidth]{%
        \expandedheading{0.101178}{RGB}%
        \expandedheading{0.303533}{EAG-PT~\cite{yang2026eagpt}}%
        \expandedheading{0.501963}{GS-IR~\cite{liang2024gsir}}%
        \expandedheading{0.700393}{GI-GS~\cite{chen2025gigs}}%
        \expandedheading{0.898822}{Ours}%
        \hfill
    }\par}
    \vspace{-2mm}
    \caption{\textbf{Relighting comparison with Gaussian baselines on ScanNet++}~\cite{yeshwanthliu2023scannetpp}}
    \label{fig:supp_relighting_scannetpp_gaussian}
\end{figure*}

\ifarxiv\clearpage\fi
\newcommand{\echoheadings}{%
    {\footnotesize
    \newcommand{\relightheading}[2]{\rlap{\hspace{##1\linewidth}\makebox[0pt]{##2}}}
    \makebox[\linewidth]{%
        \relightheading{0.101178}{RGB}%
        \relightheading{0.303533}{EAG-PT~\cite{yang2026eagpt}}%
        \relightheading{0.501963}{GS-IR~\cite{liang2024gsir}}%
        \relightheading{0.700393}{GI-GS~\cite{chen2025gigs}}%
        \relightheading{0.898822}{Ours}%
        \hfill
    }\par}}

\begin{figure*}[p]
    \centering
    \includegraphics[width=\linewidth]{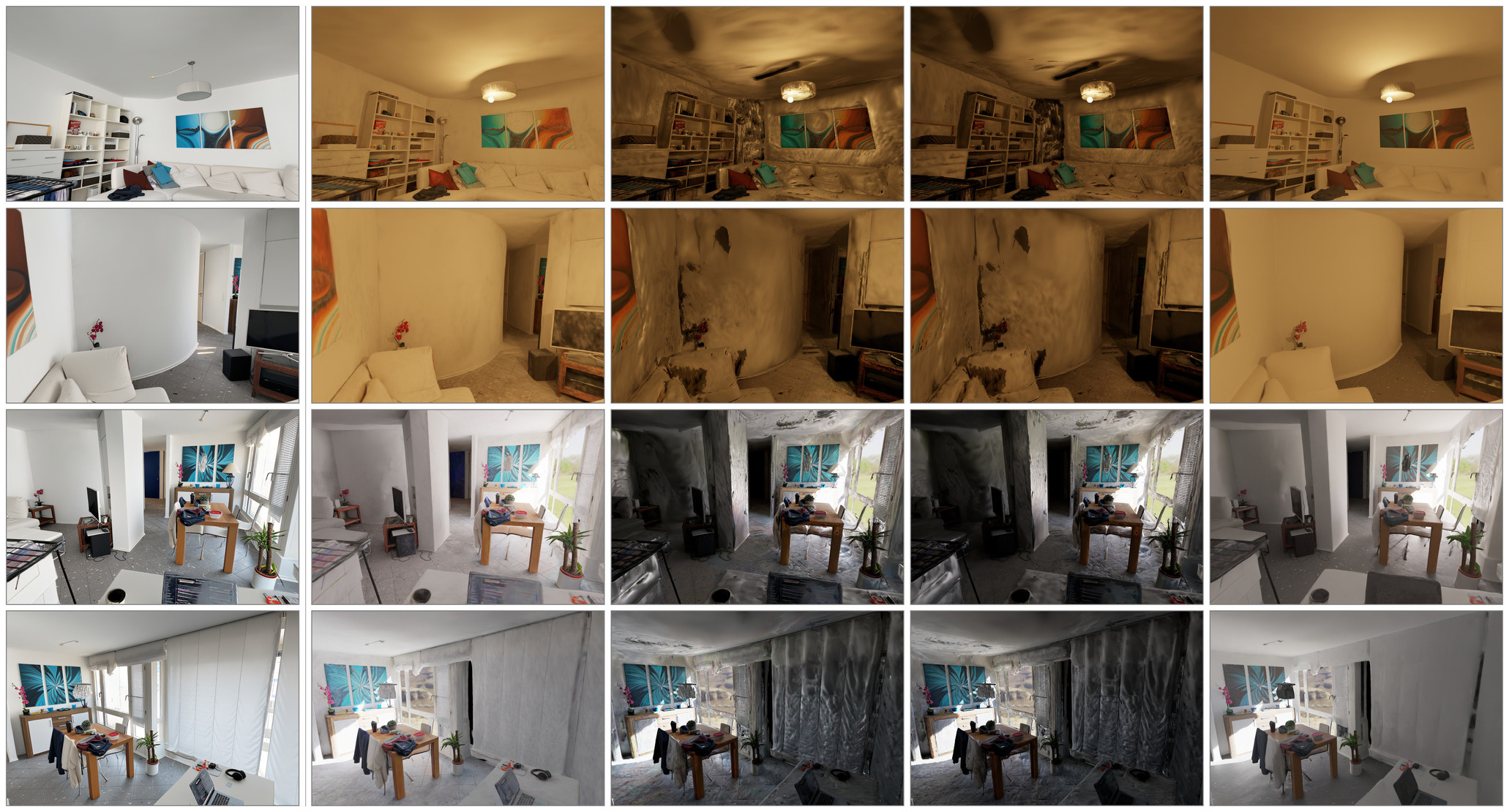}\par
    \vspace{1pt}
    \echoheadings
    \vspace{-2mm}
    \caption{\textbf{Relighting comparison on the Echo-3 apartment}~\cite{spaitial2026echo3gallery}. The RGB column renders the supplied Gaussians under their original appearance.}
    \label{fig:supp_relighting_echo3_apartment}
\end{figure*}

\begin{figure*}[p]
    \centering
    \includegraphics[width=\linewidth]{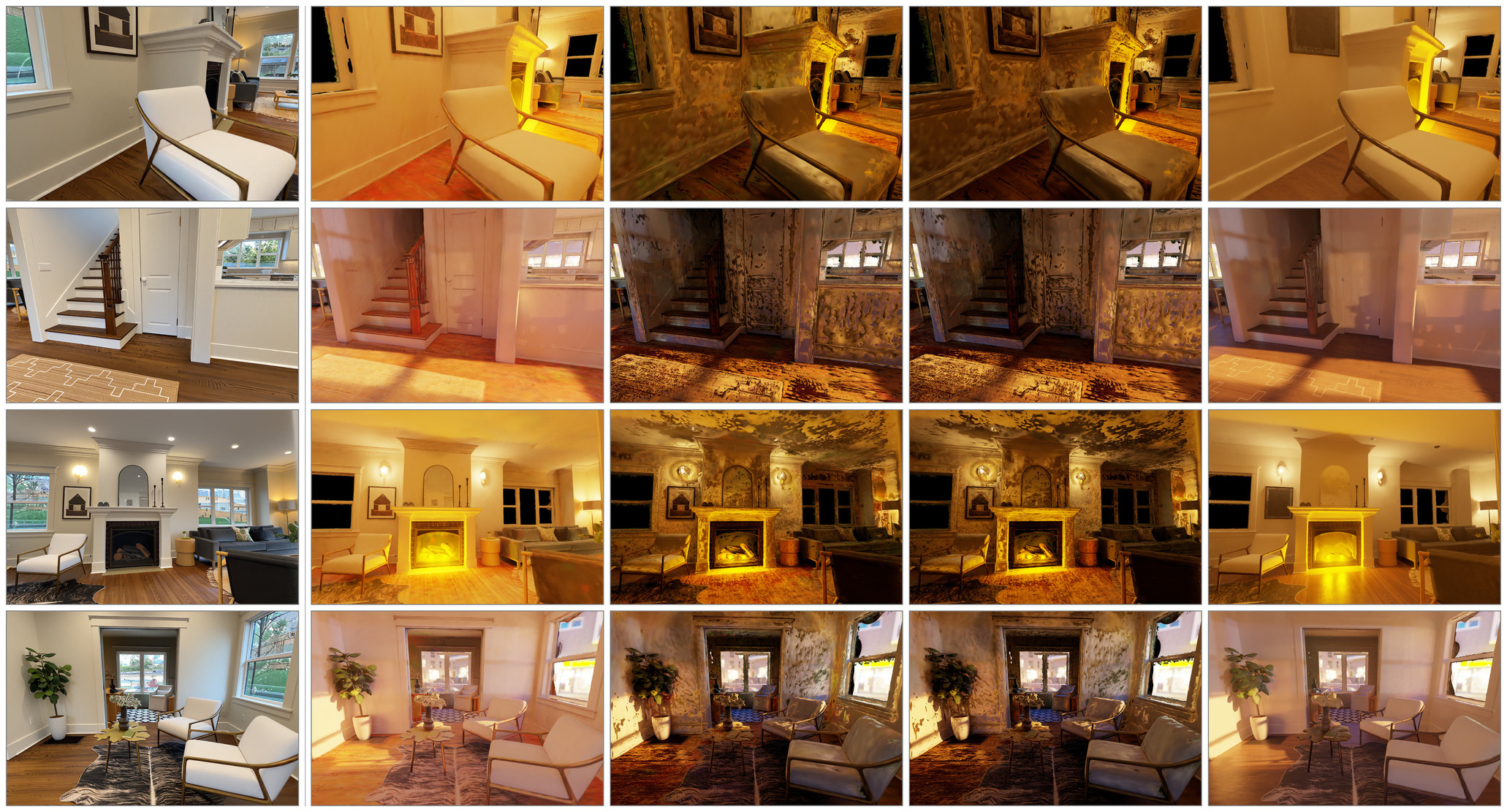}\par
    \vspace{1pt}
    \echoheadings
    \vspace{-2mm}
    \caption{\textbf{Relighting comparison on the Echo-3 fireplace lounge}~\cite{spaitial2026echo3gallery}.}
    \label{fig:supp_relighting_echo3_fireplace}
\end{figure*}

\clearpage
\begin{figure*}[tp]
    \centering
\begin{lstlisting}[style=prompt]
Audit EVERY listed parent region in this ONE image for material-part segmentation.
The goal is regions with approximately uniform PBR roughness and metallic behavior.

Inputs are supplied by filename in this order:
1. photo.png: the unmodified full RGB image.
2. overlay_ids.png: the same image with cyan region boundaries and numeric parent IDs. Labels are navigation aids; crowded labels must be resolved using the per-parent crop and registry.
3. roughness_rgbx.png: the full-image RGBX roughness map described below.
4. crop_pNNN.png for every listed parent: a side-by-side pair [plain RGB crop | the identical crop with ONLY this parent's boundary outlined in cyan]. Boundary outlines include separate components and holes. The left panel is the RGB crop that the downstream segmenter will see.
The attached registry lists every parent ID, its original-image area and bounding box, its crop box, and its crop filename. Every parent has a close-up, including tiny parents. Image coordinates use x right and y down; box maxima are exclusive.

roughness_rgbx.png is an RGBX-predicted roughness map for the same full image, spatially aligned to photo.png. Black means lower predicted roughness (smoother/glossier); white means higher predicted roughness (rougher/more matte). Use spatially coherent changes as additional evidence of material regions, checking their correspondence to the RGB image and each parent's actual boundary. The map can be biased and contain texture, shading or prediction artifacts; its absolute values are not calibrated material estimates, and brightness differences alone do not establish distinct materials. This is a roughness map, not a metallic map. Only this full-image roughness map is supplied; there are no roughness crops. Extraction queries must still describe visible RGB appearance and location because the downstream segmenter receives only the plain RGB crop.

Judge only visible surfaces belonging to each parent. Other regions and objects visible through holes are outside that parent even when they appear inside its bounding rectangle. Do not transfer a proposed part from one parent to another. If region membership or material evidence is unclear, return uncertain rather than assuming the region is uniform.
Ignore color patterns, illumination, shadows, and reflections alone. Separate visibly different materials or finishes; do not split identical material merely because it belongs to different objects.

For each parent return keep if it is already sufficiently uniform, uncertain if evidence is insufficient, or split otherwise. For split, choose one dominant material to remain as the residual and list the other visible material parts to extract. Do not request a mask for the residual or the whole parent. Prefer extracting small contrasting parts from a dominant surface. If several large materials are mixed, list the non-residual materials too. Do not invent parts. Group repeated instances of the same part/material within this parent into one extraction query.

Each extraction query must be a concise POSITIVE description of visible appearance, owning object and location within the LEFT crop panel for this parent. The segmenter will receive only that plain RGB crop. Do not mention masks, IDs, panels, image filenames or invisible properties. Do not use "without", "excluding", or "everything except".

Return JSON only:
{"audits":[{"parent_id":1,"action":"keep|split|uncertain","object":"brief description","reason":"brief visual justification","residual_material":"material/finish, or unknown","parts":[{"part":"name","material":"material/finish","query":"positive description"}]}]}
Return exactly one audit for every parent ID in the registry, in registry order, with no missing, duplicate or extra IDs. Keep and uncertain require an empty parts list. Split requires 1 to 8 entries; if a reliable plan needs more, return uncertain. No global pooled parts and no pixel masks are requested.
\end{lstlisting}
    \vspace{1mm}
\begin{lstlisting}[style=prompt, title={\footnotesize Appended to the task message in the unlabeled-region pass}]
Note on parent {pid}: it is not one object. It is the set of pixels that no other region covers, mostly objects that were never segmented, sometimes in several separate pieces. Its residual pixels stay unassigned, so for split list every visible material in it as a part, including the dominant one; return keep only if all of its pixels are one material.
\end{lstlisting}
\begin{lstlisting}[style=prompt, title={\footnotesize Grounding template of $\mathcal S$ (WeVisOne-VL-4B), one call per query}]
Locate the instances that match the following description and provide the alpha mattes: {query}
\end{lstlisting}
    \caption{\textbf{Segmentation VLM prompt.} The middle box adds instructions for pixels without an initial mask. The bottom box shows the template used to ground each extraction query.}
    \label{fig:supp_prompt_seg}
\end{figure*}

\begin{figure*}[tp]
    \centering
\begin{lstlisting}[style=prompt]
You are a vision model doing a BLIND per-instance material estimation from images, for {n} views of a rendered {scene}. Work ONLY inside these {n_word} directories and open ONLY the files listed below. Do NOT open, list, grep or search any other directory or file (nothing in [data directory], nothing in [code repository], no other view directories), and do not look for ground truth, labels or instance names anywhere. Use the Read tool to look at images.

View directories (process them one after the other):
{dirs}

Files in each view directory:
- photo.png: a 1024x1024 rendering of the room from that view.
- overlay_ids.png: the same photo with instance outlines in cyan and each instance's numeric id drawn at its centroid.
- instances_blind.json: a list of instances with fields id, area_fraction, bbox_xyxy, centroid_xy, crop (a crop filename or null).
- crop_<id>.png: for the larger instances, a close-up pair [plain crop | same crop with the instance outlined in cyan].

Task, for EVERY id in each view's instances_blind.json: judge from the images what the object is and what material it has, and estimate its PBR parameters using this convention: roughness in [0,1] where 1.0 = fully matte/diffuse and 0.0 = perfectly smooth/mirror; metallic in [0,1] where 1.0 = a metal (mirrors count as metallic 1.0, roughness 0.0). Judge from appearance: sharp reflections or bright tinted highlights indicate low roughness / metal; soft broad sheen indicates a satin dielectric; no highlight at all indicates matte. For instances with no crop (tiny ones), use the overlay and your best guess from context and mark confidence "low".

Procedure per view: read photo.png and overlay_ids.png first, then instances_blind.json, then every crop_<id>.png it lists. Then write ONE file in that view directory, predictions.json, a JSON list with one entry per id: {"id": int, "object": str, "material": str, "roughness": float, "metallic": float, "reasoning": str (one sentence, what you saw), "confidence": "high"|"medium"|"low"}. Write it with the Write tool. Judge each view on its own evidence; the same object may appear in several views and that is fine. Do not write anything else. In your final reply, state for each view how many entries you wrote and list any ids you were unsure about.
\end{lstlisting}
    \caption{\textbf{Material VLM prompt.} Each session processes five views of one scene. The ScanNet++ variant describes photographs. Internal paths are redacted.}
    \label{fig:supp_prompt_mat}
\end{figure*}

\begin{figure*}[tp]
    \centering
\begin{lstlisting}[style=prompt]
System prompt:
You are an expert judge in a perceptual study of relit indoor scenes. Each request shows one room from one camera, lit by a new light source and rendered from reconstructions made by different methods. A reference image shows the same room from the same camera as captured, under its original lighting: use it to judge materials and shapes, not the light. Judge which image looks most like a real photograph of the room under the new light. Consider materials, light and shadows, reflections, and visible artifacts. Image letters are arbitrary labels; their order means nothing. Give a brief justification, then your choice.

User message:
Reference (the room as captured, original light): <image>
Image A: <image>
Image B: <image>
Image C: <image>
Image D: <image>
Which relit image looks most realistic? Consider materials, illumination, and visible artifacts.

Pairwise queries show Images A and B only and ask:
Which of the two relit images looks more realistic? Consider materials, illumination, and visible artifacts. Answer tie only if neither is more realistic.

Answer (JSON schema): {"justification": <string>, "choice": "A" | "B" | "C" | "D"}  (pairwise: "A" | "B" | "tie")
\end{lstlisting}
    \caption{\textbf{Prompt of the VLM judge} (\cref{subsec:supp_perceptual}).}
    \label{fig:supp_prompt_judge}
\end{figure*}

 \fi

\end{document}